\documentclass{article}
\usepackage[T1]{fontenc}
\usepackage{iclr2027_conference,times}
\usepackage{amsmath,amssymb,bm}
\usepackage{hyperref}
\usepackage{url}
\usepackage{booktabs}
\usepackage{wrapfig}
\usepackage{array}
\usepackage{makecell}
\usepackage{graphicx}
\usepackage[normalem]{ulem} 
\usepackage{adjustbox}
\usepackage{caption}
\usepackage{algorithm}
\usepackage{algpseudocode}

\title{OmniZPD: Token Compression via Policy Optimization and Self-Distillation for Omni-Modal Reasoning}

\author{
\begin{tabular}{c}
\textbf{
Naiming Liu$^{*1}$ \qquad
Zhiheng Wu$^{*\S2}$ \qquad
Weixiang Xu$^{2}$ 
}
\\[0.15em]
\textbf{
Tong Wang$^{2}$ \qquad
Bowen Liu$^{3}$ \qquad
Pengpeng Shao$^{4}$ \qquad
Ying Ma$^{\dagger1}$
}
\\[0.25em]
{\normalfont
$^{1}$ HIT
\qquad
$^{2}$ CASIA
\qquad
$^{3}$ HKUST
\qquad
$^{4}$ THU
}
\\[0.4em]
{\normalfont\small
$^{*}$ Equal contribution.
\qquad
$^{\S}$ Project leader.
\qquad
$^{\dagger}$ Corresponding author: \texttt{y.ma@hit.edu.cn}
}
\end{tabular}
}

\iclrfinalcopy

\begin{document}
\maketitle
\begin{abstract}
Omni-modal large language models (OmniLLMs) suffer from high inference costs due to dense audio-visual token redundancy. Existing token compression methods often discard reasoning-critical evidence, as sparse final-answer rewards fail to supervise intermediate thinking processes. We propose \textbf{OmniZPD}, an efficient compression framework integrating policy optimization and self-distillation. OmniZPD features a unified, ratio-conditioned selector that jointly evaluates audio-visual token importance based on queries, compression budgets, and local cross-modal contexts. Keeping the backbone frozen, we optimize the selector using a bounded reward that combines task correctness with self-distillation feedback, enforcing consistent reasoning predictions between full and compressed inputs. At inference, a single trained selector deterministically prunes tokens and flexibly adapts to varying retention budgets without retraining. Experiments across multiple omni-modal reasoning benchmarks show that OmniZPD significantly outperforms existing baselines, achieving a 2.79× prefill speedup while retaining 91.8\% of the full-input accuracy with merely 20\% of audio-visual tokens.

\end{abstract}

\section{Introduction}
\label{sec:introduction}
Omni-modal large language models (OmniLLMs) have demonstrated
strong capabilities in complex multimodal understanding and
reasoning by jointly modeling audio, video, and
text~\citep{hurst2024gpt, li2024baichuan, xu2025qwen3, ye2026omnivinci}.
However, dense audio-visual inputs produce large numbers of
tokens, substantially increasing context length and
computational cost.
Multimodal token compression reduces the input to the language
decoder by selecting or merging redundant
representations~\citep{zhang2024sparsevlm, yang2025topv,
alvar2025divprune, shi2023crossget, ye2025atp},
offering a practical path toward efficient omni-modal
reasoning~\citep{yang2025visionzip}.
For models with explicit reasoning, compression must preserve
the multimodal evidence needed for both intermediate reasoning
and answer generation within a limited token
budget~\citep{sun2025video}.

Existing compression methods typically estimate token importance using attention\citep{chen2024image}, feature similarity\citep{bolya2022token}, or cross-modal relevance\citep{tao2026omnizip, zhong2026omni}, but these criteria often misalign with downstream reasoning needs\citep{yu2025frame, zhang2025q}. Consequently, recent works have explored policy optimization to learn input selection directly from task feedback\citep{wang2026top, lee2026refocus}. For instance, TSPO\citep{tang2026tspo} optimizes video frame sampling via question-answering rewards, while SCORE~\citep{wang2026dynamic} learns visual token compression through generation-quality and sparsity signals.
However, extending these unimodal paradigms to omni-modal reasoning introduces unique challenges due to audio-visual complementarity. Because audio-visual information density is highly asymmetric and temporally misaligned, applying independent pruning risks destroying the cross-modal context required to interpret the remaining tokens (e.g., a visual cue may become meaningless without its accompanying sound). This necessitates a unified selection policy that jointly evaluates token relevance and cross-modal dependencies under a shared compression budget.

\begin{figure}[t]
    \centering
    \includegraphics[width=\linewidth]{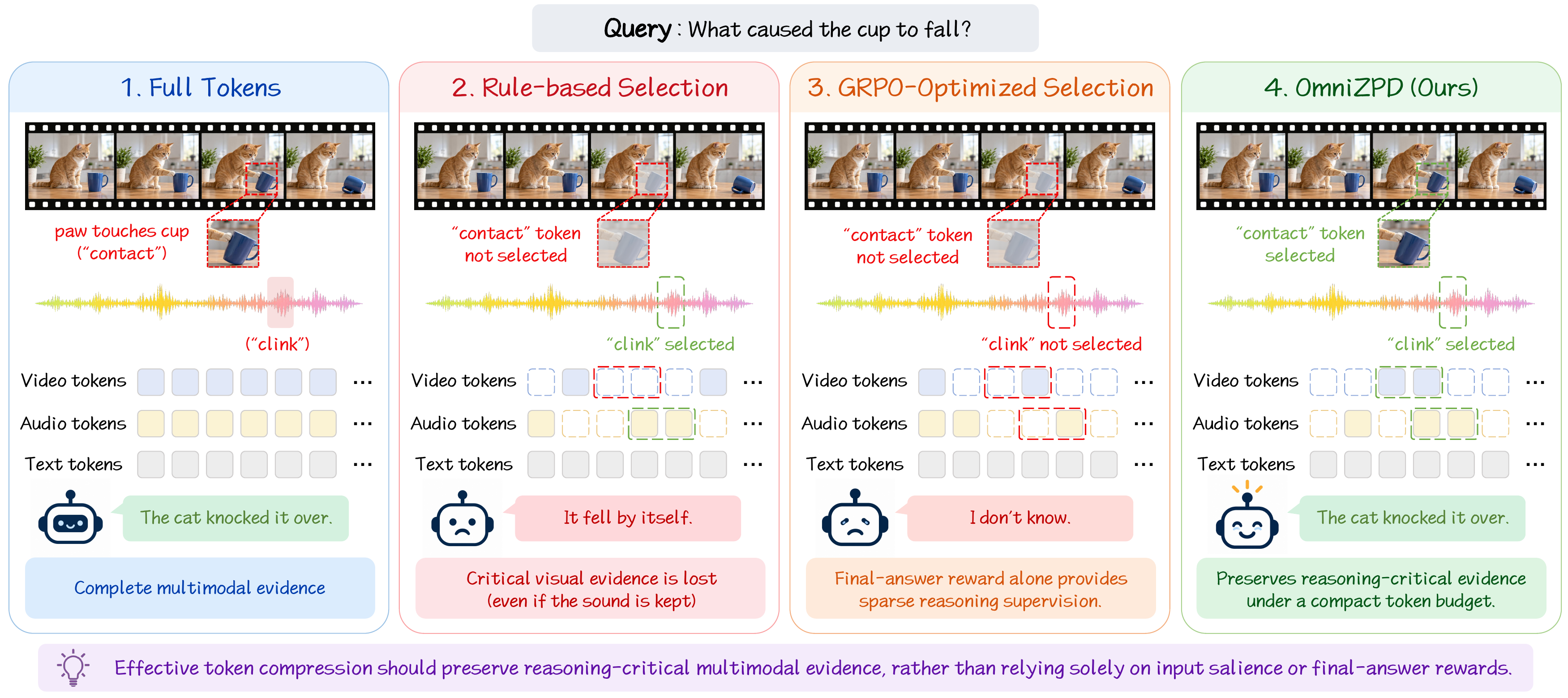}
    \caption{
    Motivation for OmniZPD.
    Token compression should preserve complementary
    audio-visual evidence needed for reasoning,
    beyond input importance or final-answer feedback alone.
    }
    \label{fig:motivation}
\end{figure}

Beyond the selection mechanism, the supervision signal determines what information compression preserves. Fig.~\ref{fig:motivation} illustrates this challenge: the cat's contact with the cup and the accompanying sound provide complementary evidence for explaining why the cup falls. Rule-based selection may discard these cues when predefined importance scores fail to capture their joint reasoning value. Furthermore, for OmniLLMs with explicit thinking, relying solely on final-answer rewards is insufficient. A compressed input might yield a correct answer through guessing or spurious cues, leaving the intermediate reasoning unsupported by genuine multimodal evidence. Conversely, an incorrect answer fails to indicate whether critical evidence was actually preserved. Consequently, final-answer correctness provides limited guidance on the faithfulness of the reasoning trajectory. This raises a central question: \textbf{How can intermediate reasoning guide audio-visual token selection?}

To address this question, we examine how token selection alters the model's predictions during reasoning, using full-input predictions as a reference. Inspired by on-policy distillation (OPD)~\citep{agarwal2024policy} and self-distillation, we evaluate the same frozen OmniLLM under both full and compressed inputs, conditioned on identical reasoning prefixes generated by the compressed model. This comparison directly measures the impact of compression along the actual reasoning trajectory, yielding dense supervision signals beyond mere final-answer correctness. Furthermore, because our optimization objectives—spanning discrete answer correctness and generative distribution discrepancies—are non-differentiable, they preclude standard backpropagation. We therefore aggregate these discrepancies into a bounded reward and employ policy optimization to train the selector end-to-end for faithful evidence retention.

Based on this insight, we propose \textbf{OmniZPD}, a token compression framework that synergizes policy optimization and self-distillation for omni-modal reasoning. OmniZPD employs a lightweight, unified selector shared across audio and video modalities. Conditioned on textual queries, local cross-modal features, and a target retention ratio, this single policy jointly evaluates audio-visual token importance by modeling cross-modal dependencies across compression budgets. During training, we sample multiple compressed selections per input and prompt the frozen OmniLLM to generate corresponding reasoning trajectories. We then construct a bounded reward that integrates answer correctness, prediction confidence, and self-distillation feedback. By optimizing the selector via advantage-based policy gradients, OmniZPD learns to balance final answer quality with reasoning consistency, entirely without modifying the backbone OmniLLM.

Notably, the heavy computational overhead of policy sampling and self-distillation is strictly confined to the training phase. At inference, OmniZPD requires merely a single lightweight forward pass for deterministic token selection, introducing negligible latency. Furthermore, thanks to the ratio-conditioned design, a single trained selector can seamlessly adapt to varying retention budgets at deployment without retraining, offering flexible scaling across diverse hardware constraints. Extensive evaluations across multiple omni-modal reasoning benchmarks demonstrate the superiority of our approach: by retaining only 20\% of the audio-visual tokens, OmniZPD achieves a 2.79× prefill speedup while preserving \textbf{91.8\%} of the full-input performance \textit{on average}.

Our main contributions are summarized as follows:

\begin{itemize}
\item We propose a novel supervision paradigm for omni-modal compression that leverages self-distillation along student-generated reasoning trajectories, providing dense feedback to preserve faithful intermediate reasoning beyond sparse final-answer rewards. 

\item We introduce \textbf{OmniZPD}, an RL-driven framework with a ratio-conditioned unified selector. It inherently captures audio-visual synergies and dynamically adapts to diverse computational constraints at inference without retraining. 
\item Extensive experiments across multiple omni-modal reasoning benchmarks demonstrate that OmniZPD establishes a new state-of-the-art performance-efficiency trade-off. 
\end{itemize}

\section{Related Work}
\label{sec:related_work}

\paragraph{Omni-Modal Models and Reasoning.}
Omni-modal large language models (OmniLLMs) jointly
process audio, video, and text to support understanding
across modalities.
Representative models, including GPT-4o~\citep{hurst2024gpt}, Baichuan-Omni~\citep{li2024baichuan},
and the Qwen-Omni series~\citep{team2026qwen3}, integrate complementary
audio-visual evidence for multimodal tasks.
Video captures appearance, motion, and spatial
relationships, while audio conveys speech, environmental
sounds, and vocal characteristics.
Combining these signals supports understanding events
and interactions that may be ambiguous within a single
modality~\citep{liu2026ovibench}.
Beyond multimodal perception, reasoning-enabled models
such as Qwen3-Omni-30B-A3B-Thinking~\citep{xu2025qwen3} generate explicit
reasoning traces before producing final responses~\citep{wu2026see, kulkarni2026avatar}.
These models connect observations across modalities
through intermediate reasoning steps, motivating
the study of both answer accuracy and the evidence
supporting the reasoning process.
For input compression, preserving the final answer
alone may not reflect whether intermediate predictions
remain consistent with those under full inputs.
OmniZPD studies this problem by learning audio-visual
token selection guided by answer feedback and
reasoning distribution consistency.
\paragraph{Multimodal Compression and Learned Selection.}
Token compression reduces multimodal inference costs by
removing or merging redundant
representations~\citep{shen2024longvu, shao2026holitom,
liu2025video, liu2025hybrid}.
ToMe~\citep{bolya2022token} merges similar tokens,
FastV~\citep{chen2024image} prunes visual tokens using
attention scores, and DyCoke~\citep{tao2025dycoke}
exploits video redundancy.
Recent methods, including OmniZip~\citep{tao2026omnizip},
EchoingPixels~\citep{gongechoingpixels},
OmniFit~\citep{wangomnifit},
OmniSIFT~\citep{ding2026omnisift},
DASH~\citep{li2026dash},
OmniRefine~\citep{deng2026omnirefine}, and
Omni-Prune~\citep{zhong2026omni}, extend compression
to audio-visual inputs with varying redundancy
and information requirements across modalities.
A complementary direction learns selection from queries
and task feedback.
MLLM-VFS~\citep{hu2025m} and
Frame-Voyager~\citep{yu2025frame} learn query-conditioned
frame selection, while TSPO~\citep{tang2026tspo} and
related approaches~\citep{du2026appo} optimize discrete
sampling policies using downstream rewards.
OmniZPD applies policy optimization to fine-grained
audio-visual token selection through a shared selector.
It combines answer feedback with predictive distribution
consistency along student-generated reasoning trajectories,
providing distinct training signals for selections
with the same answer correctness.

\paragraph{On-Policy Distillation and Self-Distillation.}
Knowledge distillation transfers teacher behavior to a
student~\citep{gu2024minillm, feng2025align}.
On-policy distillation evaluates teacher predictions on
student-generated prefixes, aligning supervision with
states encountered during student
generation~\citep{xu2025speculative, cideron2025diversity}.
For example, GKD~\citep{agarwal2024policy} trains students
on their own generated sequences using teacher
distributional feedback.
Self-distillation obtains supervision from the model
itself without a separately trained
teacher~\citep{tan2026self, lu2025piper}.
In on-policy self-distillation, privileged information,
such as ground-truth answers or additional context,
can inform teacher predictions evaluated on
student-generated prefixes~\citep{zhang2026fast}.
This provides feedback on intermediate predictions
beyond final-answer correctness.
Existing methods primarily use such feedback to improve
the student model~\citep{kim2025cosmos, jang2025vl2lite}.
OmniZPD instead compares full-input and compressed-input
predictions along student-generated trajectories,
converting their distributional differences into a reward
for audio-visual token selection while keeping
the language model frozen.

\section{Method}
\label{sec:method}

\subsection{Overview.}
\begin{figure*}[t]
    \centering
    \includegraphics[width=\textwidth]{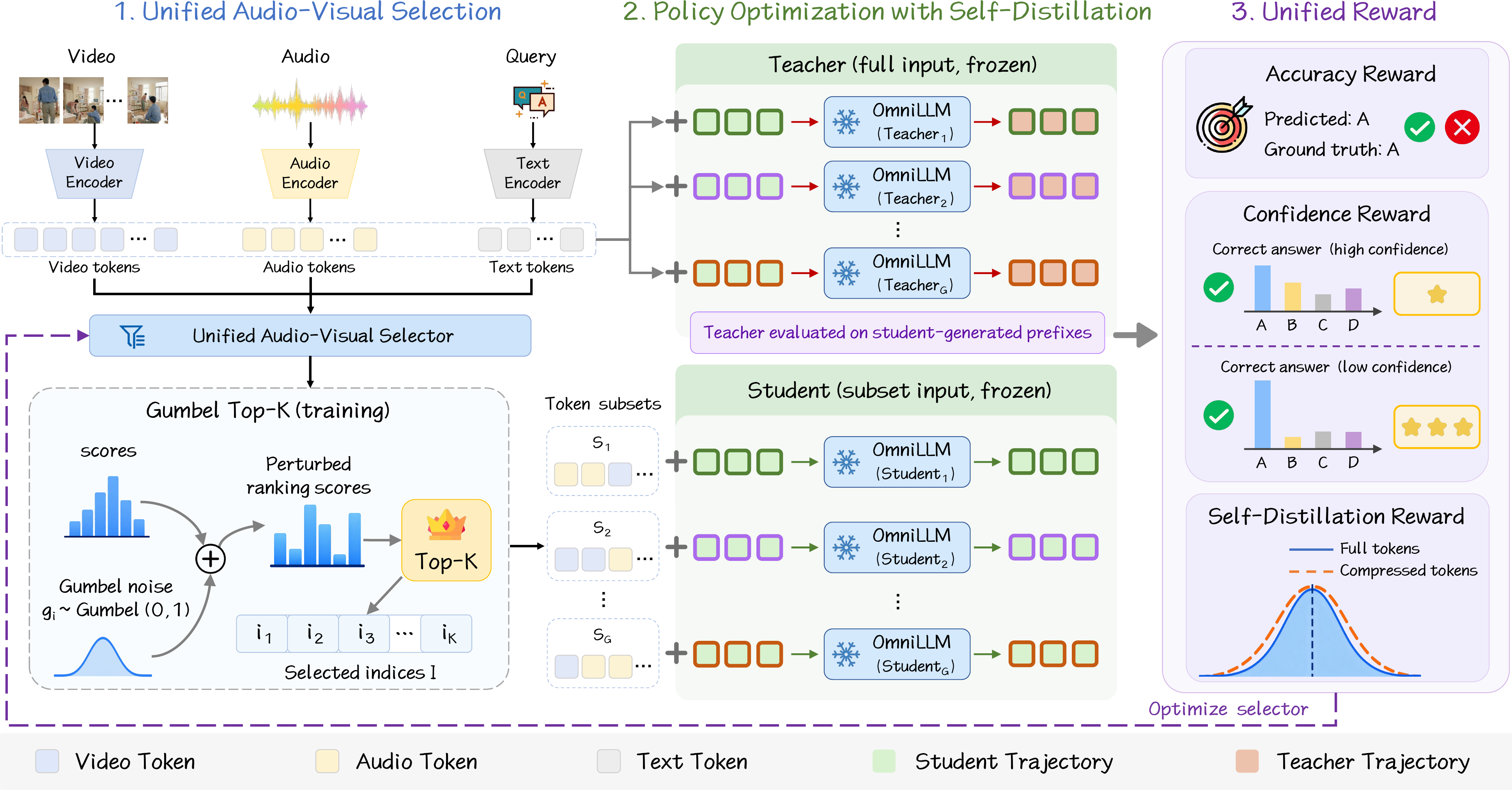}
    \caption{
    \textbf{Overview of OmniZPD.}
    Given video, audio, and a textual query, a query-conditioned audio-visual token selector samples multiple token subsets via Gumbel Top-$K$ during training. Each subset is rolled out with a frozen OmniLLM, where the student uses the selected subset while the teacher uses the full input and is evaluated on student-generated reasoning prefixes. The resulting rollouts are evaluated using accuracy, confidence, and self-distillation rewards.
    }
    \label{fig:omnizpd_overview}
\end{figure*}

As shown in Fig.~\ref{fig:omnizpd_overview}, OmniZPD combines a unified audio-visual selector with policy optimization and self-distillation for efficient omni-modal reasoning. Given audio-visual inputs, a textual query, and a retention ratio, the selector scores tokens using textual and temporal cross-modal context. It then selects tokens within modality-specific budgets while preserving the textual input.
During training, we sample multiple token selections for the same input and budget, then roll out each selection with the frozen OmniLLM to obtain a reasoning trajectory and final answer.
Answer rewards measure correctness and confidence, while self-distillation encourages consistent predictions during reasoning under full and compressed inputs.
The selector is updated through policy gradients using relative rewards across candidates.
The OmniLLM backbone remains frozen throughout training, and inference requires only a single deterministic token selection followed by response generation.

\subsection{Unified Audio-Visual Selector}
\begin{figure}[t]
    \centering
    \includegraphics[width=0.7\linewidth]{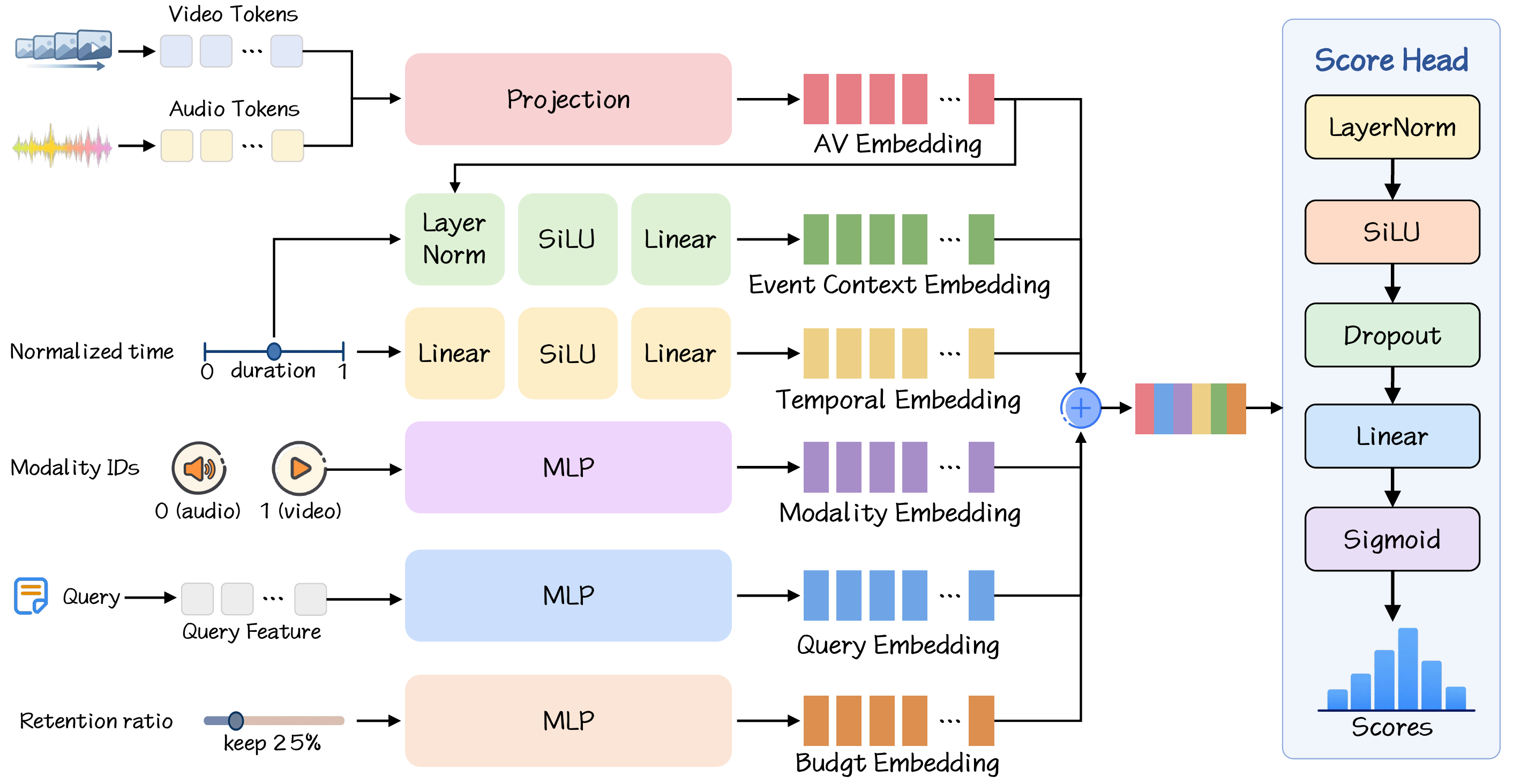}
    \caption{
        Architecture of the proposed OmniZPD selector.
        Multi-source token information is fused and fed into a lightweight score head
        to estimate token importance scores, followed by per-modality normalization
        and token selection.
    }
    \label{fig:omnizpd_selector}
\end{figure}

As shown in Fig.~\ref{fig:omnizpd_selector}, we design a lightweight
selector shared across audio and video to compress
multimodal embeddings before they enter the language decoder.
\paragraph{Token Scoring.}
Let $X^m=\{x_j^m\}_{j=1}^{N_m}$ denote the $N_m$ input
embeddings of modality $m\in\{a,v\}$.
A shared linear projection maps audio and video features
to $z_j^m=W_xx_j^m\in\mathbb R^d$.
We obtain the textual context $\bar q$ by mean-pooling
embeddings at non-audio and non-video positions.
To capture local cross-modal context $c_b$, we group tokens into
$B$ shared temporal bins using their normalized temporal
positions $t_j^m\in[0,1]$ and aggregate each nonempty bin:
\begin{equation}
    c_b=g_{\mathrm{ctx}}\left(
    \frac{1}{|\mathcal I_b|}
    \sum_{(m,j)\in\mathcal I_b}z_j^m
    \right),
\end{equation}
where $\mathcal I_b$ contains the token indices in bin $b$,
and $g_{\mathrm{ctx}}$ consists of LayerNorm, SiLU,
and a linear layer.
To distinguish token modalities and temporal positions,
and to adapt scoring to the target compression budget,
we combine the modality, time, and budget encodings into
a conditioning vector $e_j^m\in\mathbb R^d$.
Modality tags and compression budgets are encoded
using learnable embeddings, while temporal positions
are encoded by a two-layer MLP with SiLU activation.
These three encodings are summed and fused with the token
and context features to compute the score:
\begin{equation}
\begin{aligned}
    \tilde s_j^m
    &= \operatorname{Norm}_m\!\left(f_{\mathrm{score}}(h_j^m)\right),\\
    h_j^m
    &= z_j^m + W_q\bar q + c_{b(j,m)} + e_j^m,
\end{aligned}
\end{equation}
where $W_q$ projects the textual context into $\mathbb R^d$
and $b(j,m)$ identifies the token's temporal bin.
The shared scoring head $f_{\mathrm{score}}$ consists of
LayerNorm, SiLU, a linear layer, and sigmoid.
$\operatorname{Norm}_m$ standardizes scores within modality
$m$, yielding $\tilde s_j^m$ for subsequent token selection.
\paragraph{Token Selection.}
Using the aboved scores $\tilde s_j^m$, we select
tokens within each modality's budget.
Given a target retention ratio $r\in(0,1]$, we retain
$K_m=\max\{1,\operatorname{round}(rN_m)\}$ tokens
from modality $m$.
During training, we use Gumbel Top-$K$ sampling without
replacement~\citep{kool2019stochastic}, adding random
perturbations to the scores to explore different token
combinations under a fixed budget:
\begin{equation}
    \omega_m =
    \operatorname{TopK}\left(
    \left\{\tilde s_j^m/T+g_j^m\right\}_{j=1}^{N_m},
    K_m
    \right),
    \quad
    g_j^m \overset{\mathrm{i.i.d.}}{\sim}
    \operatorname{Gumbel}(0,1),
\end{equation}
where $T>0$ is the sampling temperature and
$\omega_m=(j_1^m,\ldots,j_{K_m}^m)$ contains the selected
token indices in descending order of perturbed scores.

To optimize the selector through policy gradients,
we compute the log-probability of the sampled selection.
This sampling procedure follows a Plackett--Luce
distribution~\citep{plackett1975analysis}, giving the joint ordered selection
$\omega=(\omega_a,\omega_v)$ the log-probability:
\begin{equation}
    \log\pi_\theta(\omega\mid X,\bar q,r)
    =
    \sum_{m\in\{a,v\}}\sum_{k=1}^{K_m}
    \log
    \frac{\exp(\tilde s_{j_k^m}^m/T)}
    {\sum_{j\in\mathcal R_k^m}\exp(\tilde s_j^m/T)},
\end{equation}
where $\theta$ denotes the selector parameters,
$X=\{X^a,X^v\}$, and $\mathcal R_k^m$ is the set of
remaining candidates in modality $m$ before the
$k$-th selection.
This log-probability is used in subsequent policy updates.
The selected audio-visual tokens are passed to the language
decoder in their original input order, with all text
tokens retained.

\subsection{Policy Optimization with Self-Distillation}
\textbf{Reward Design.}
We combine answer correctness, option confidence, and
self-distillation feedback to evaluate how well the selected
tokens preserve answer quality and reasoning consistency.

(1) Accuracy Reward.
We compare the final answer extracted from the response
with the ground-truth answer, assigning
$R_i^{\mathrm{acc}}=+1$ for a correct answer and $-1$
otherwise. This reward encourages the selector to retain
tokens that support correct answers.

(2) Confidence Reward.
To distinguish rollouts with identical correctness across multiple-choice and open-ended benchmarks, we define a unified confidence reward:
\begin{equation}
    R_i^{\mathrm{conf}} = 
    \begin{cases} 
      \tanh\left( \log p_i(y^\star) - \log \sum_{y \neq y^\star} p_i(y) \right), & \text{multiple-choice} \\[4pt]
      \tanh\left( \frac{1}{|S^\star|} \sum_{t=1}^{|S^\star|} \log p_i(s_t^\star \mid s_{<t}^\star) \right), & \text{open-ended}
    \end{cases}
\end{equation}
where $\mathcal{Y}$ is the set of candidate options, $y^\star \in \mathcal{Y}$ is the correct option, $S^\star = (s_1^\star, \dots, s_{|S^\star|}^\star)$ is the ground-truth sequence of length $|S^\star|$, and $p_i(\cdot)$ denotes the predicted probability in the $i$-th rollout. The $\tanh$ function bounds the reward to $(-1, 1)$ for training stability. This reward encourages retaining tokens that elevate predictive confidence.

(3) Self-Distillation Reward.
To assess support for intermediate reasoning, we use the
same frozen OmniLLM as the teacher with full inputs and
the student with compressed inputs.
Both are conditioned on student-generated prefixes,
measuring the effect of compression along the student's
actual reasoning trajectory, even when the final answer
is incorrect.
We define a bounded reward using their average KL divergence:
\begin{equation}
    R_i^{\mathrm{sd}}
    =
    2\exp\left(
    -\frac{1}{\tau_{\mathrm{sd}}L_i}
    \sum_{t=1}^{L_i}
    D_{\mathrm{KL}}(p_{\mathrm T}^{i,t}\Vert p_{\mathrm S}^{i,t})
    \right)-1,
\end{equation}
where $p_{\mathrm T}^{i,t}$ and $p_{\mathrm S}^{i,t}$ are
the next-token distributions under full and compressed
inputs, respectively, given the same prefix $u_{i,<t}$.
$L_i$ is the number of reasoning tokens, and
$\tau_{\mathrm{sd}}>0$ controls reward sensitivity. This reward encourages the selector to preserve multimodal
evidence that keeps reasoning predictions close to those
under full inputs, providing supervision beyond
final-answer correctness.

The total reward is
\begin{equation}
    R_i
    =
    \lambda_{\mathrm{acc}}R_i^{\mathrm{acc}}
    +
    \lambda_{\mathrm{conf}}R_i^{\mathrm{conf}}
    +
    \lambda_{\mathrm{sd}}R_i^{\mathrm{sd}},
\end{equation}
where each component lies in $[-1,1]$ and the
weights $\lambda_{\mathrm{acc}}$,
$\lambda_{\mathrm{conf}}$, and $\lambda_{\mathrm{sd}}$
control their contributions.

\paragraph{Policy Update.}
We use the rewards above to optimize the selection policy
$\pi_\theta$.
For the same input and retention ratio, we sample $G>1$
selection sequences $\{\omega_i\}_{i=1}^{G}$ and compute
their rewards $R_i$.
We obtain leave-one-out advantages using the mean reward
of the other selections as a baseline~\citep{ahmadian2024back}:
\begin{equation}
    A_i=R_i-\frac{1}{G-1}\sum_{j\neq i}R_j.
\end{equation}

We then combine $A_i$ with the selection log-probability
$\log\pi_\theta(\omega_i\mid X,\bar q,r)$ defined above
to form the policy gradient loss:
\begin{equation}
    \mathcal L_{\mathrm{policy}}
    =
    -\frac{1}{G}\sum_{i=1}^{G}
    \operatorname{sg}(A_i)\,
    \frac{\log\pi_\theta(\omega_i\mid X,\bar q,r)}
    {K_a+K_v},
\end{equation}
where $\operatorname{sg}$ denotes stop-gradient and
$K_a+K_v$ is the total number of retained audio-visual
tokens used to normalize the log-probability.
Gradients flow through the Plackett--Luce log-probability
to the token scores, encouraging selections with rewards
above the baseline and discouraging those below it.
Only the selector is updated; the OmniLLM remains frozen.

\subsection{Training and Inference}
\paragraph{Training.}
We train the selector in two stages.
First, we initialize it through supervised learning using
selection targets produced by a rule-based method.
Second, we perform policy optimization using the rewards
and leave-one-out advantages, progressively
introducing lower retention ratios and reducing the
sampling temperature.
The OmniLLM remains frozen throughout training.
\paragraph{Inference.} At inference time, the same trained selector supports
different retention ratios without retraining.
Given a target ratio, it performs a single deterministic
top-$K_m$ selection within each modality.
Selected tokens retain their original order, and all
text tokens are preserved.
No teacher evaluation or policy sampling is required.

\begin{table}[t]
\centering

\captionsetup{skip=6pt}

\caption{
Comparison with audio-visual token compression methods on omni-modal reasoning benchmarks.
Avg. denotes the average performance retention relative to the Full Tokens model across all evaluated benchmarks.
Bold numbers indicate the best results, while underlined numbers indicate the second-best results under each token retention ratio.
}

\label{tab:main_results}

\begingroup
\small

\setlength{\tabcolsep}{3.2pt}
\renewcommand{\arraystretch}{1.05}

\resizebox{\columnwidth}{!}{%
\begin{tabular}{lccccccc}

\toprule

\textbf{Method}
&
\textbf{Retained}
&
\textbf{DailyOmni}
&
\textbf{WorldSense}
&
\textbf{AVUTBench}
&
\textbf{VideoMME}
&
\textbf{OmniVideoBench}
&
\textbf{Avg.}
\\

\midrule

Full Tokens
&100\%
&75.65
&53.67
&72.67
&74.85
&40.63
&100.0\%
\\

\midrule

Random
&10\%
&54.38
&41.38
&52.70
&59.44
&31.34
&75.4\%
\\

Uniform-T
&10\%
&55.64
&39.86
&53.29
&59.23
&33.45
&76.1\%
\\

OmniZip
&10\%
&60.42
&44.06
&57.97
&64.03
&35.75
&82.6\%
\\

DASH
&10\%
&58.07
&43.72
&\uline{58.28}
&63.94
&34.36
&81.4\%
\\

OmniRefine
&10\%
&59.61
&\uline{44.49}
&58.16
&\uline{66.71}
&\uline{36.36}
&83.6\%
\\

OmniPrune
&10\%
&\uline{61.58}
&43.22
&56.65
&62.29
&34.24
&81.3\%
\\

OmniZPD
&10\%
&\textbf{62.73}
&\textbf{46.27}
&\textbf{59.65}
&\textbf{67.10}
&\textbf{37.01}
&\textbf{85.9\%}
\\

\midrule

Random
&20\%
&61.57
&45.03
&59.32
&63.47
&33.94
&82.9\%
\\

Uniform-T
&20\%
&60.60
&46.36
&59.76
&62.48
&35.78
&83.5\%
\\

OmniZip
&20\%
&\uline{66.15}
&48.53
&62.20
&69.04
&37.65
&89.3\%
\\

DASH
&20\%
&65.55
&49.03
&62.92
&68.32
&35.87
&88.7\%
\\

OmniRefine
&20\%
&62.18
&48.28
&60.99
&68.14
&\uline{38.52}
&87.6\%
\\

OmniPrune
&20\%
&64.29
&47.21
&60.33
&67.52
&35.18
&86.5\%
\\

OmniZPD
&20\%
&\textbf{67.78}
&\textbf{50.35}
&\textbf{64.07}
&\textbf{70.33}
&\textbf{38.96}
&\textbf{91.8\%}
\\

\midrule

Random
&30\%
&64.93
&48.33
&65.41
&67.99
&34.18
&88.5\%
\\

Uniform-T
&30\%
&66.75
&48.78
&65.47
&67.69
&36.84
&90.0\%
\\

OmniZip
&30\%
&\uline{70.45}
&50.18
&69.75
&70.63
&38.14
&94.2\%
\\

DASH
&30\%
&69.61
&50.99
&68.01
&69.86
&37.77
&93.3\%
\\

OmniRefine
&30\%
&67.79
&\uline{51.47}
&66.37
&\uline{70.93}
&\uline{39.55}
&93.3\%
\\

OmniPrune
&30\%
&66.72
&48.80
&67.23
&69.31
&37.81
&91.3\%
\\

OmniZPD
&30\%
&\textbf{72.02}
&\textbf{52.36}
&\textbf{70.13}
&\textbf{71.89}
&\textbf{40.37}
&\textbf{96.6\%}
\\

\bottomrule

\end{tabular}
}

\endgroup

\end{table}

\section{Experiments}
\label{sec:experiments}

\subsection{Evaluation Setups and Implementation Details}

\textbf{Benchmarks.}
We evaluate OmniZPD on five representative omni-modal reasoning benchmarks, including DailyOmni~\citep{zhou2025daily}, WorldSense~\citep{hong2026worldsense}, AVUTBench~\citep{yang2025audio}, VideoMME~\citep{fu2025video}, and OmniVideoBench~\citep{li2026omnivideobench}. These benchmarks cover diverse audio-visual understanding tasks, including video understanding, audio-visual joint reasoning, and complex multimodal question answering, providing a comprehensive evaluation of omni-modal understanding and reasoning capabilities.

\textbf{Comparison Methods.}
We compare OmniZPD with existing audio-visual token compression methods, including Random-Global, Uniform-Temporal, OmniZip~\citep{tao2026omnizip}, DASH~\citep{li2026dash}, OmniRefine~\citep{deng2026omnirefine}, and Omni-Prune~\citep{zhong2026omni}. Random-Global and Uniform-Temporal are adopted as basic token selection baselines to evaluate random selection and temporal sampling strategies. OmniZip, DASH, OmniRefine, and Omni-Prune represent recent token importance estimation-based compression approaches. All methods are evaluated using the same Qwen3-Omni-30B-A3B-Thinking backbone under identical token retention ratios for fair comparison.

\textbf{Implementation Details.}
We use Qwen3-Omni-30B-A3B-Thinking~\citep{xu2025qwen3}
as the frozen backbone and train a 2.68M-parameter
audio-visual selector.
Cold-start uses 500 OmniVideo
examples~\citep{cai2026omnivideo}, with token selection
targets generated by voting-based aggregation under a fixed token budget over four
rule-based importance estimators.
The rules and voting procedure are detailed in the appendix.
Policy optimization uses 5000 OmniVideo examples
and $G=4$ selections per input.
We use at most 16 frames per video.
All experiments run on 8 NVIDIA H800 GPUs in bfloat16.
We use AdamW~\citep{loshchilov2017decoupled} with
learning rates of $1\times10^{-4}$ for supervised
initialization and $3\times10^{-5}$ for policy
optimization, and train the selector for one epoch.

\subsection{Main Results}

\paragraph{Main Results.}
Table~\ref{tab:main_results} compares OmniZPD with
representative audio-visual token compression methods
across five benchmarks at retention ratios of 10\%,
20\%, and 30\%. OmniZPD achieves the highest accuracy among compression methods on every benchmark at all evaluated budgets,
showing consistent advantages across tasks and compression levels.
With only 10\% of audio-visual tokens retained,
OmniZPD preserves 85.9\% of the full-input model's
mean accuracy, compared with 83.6\% for OmniRefine.
The improvements also extend across individual benchmarks.
Compared with the best baseline on each benchmark,
accuracy increases from 44.49\% to 46.27\% on WorldSense
and from 58.28\% to 59.65\% on AVUTBench.
These results show that OmniZPD remains effective
when the available token budget is severely constrained.
At 20\% and 30\% retention, OmniZPD preserves 91.8\%
and 96.6\% of the full-input model's mean accuracy,
exceeding OmniZip by 2.5 and 2.4 percentage points,
respectively.
On OmniVideoBench, OmniZPD reaches 40.37\% accuracy
at 30\% retention, only 0.26 percentage points below
the full-input result of 40.63\%.
These results demonstrate a favorable trade-off between
token budget and accuracy, retaining 96.6\% of
full-input mean accuracy while removing 70\%
of audio-visual tokens.

\subsection{Ablation Study}

\begingroup
\setlength{\parindent}{0pt}
\setlength{\parskip}{9pt}
\setlength{\intextsep}{6pt}
\setlength{\columnsep}{10pt}
\captionsetup[table]{position=top,skip=6pt}


\begin{wraptable}[12]{r}{0.57\linewidth}
\centering
\caption{
Cumulative reward ablation at 20\% token retention.
Acc, Conf, and SD denote accuracy, confidence,
and self-distillation rewards, respectively.
}
\label{tab:ablation}

\footnotesize
\setlength{\tabcolsep}{2pt}
\renewcommand{\arraystretch}{1.13}

\begin{tabular*}{\linewidth}
{@{\extracolsep{\fill}}lccc@{}}
\toprule
\textbf{Configuration}
& \textbf{DailyOmni}
& \textbf{WorldSense}
& \textbf{AVUTBench} \\
\midrule
Random selection
& 61.57 & 45.03 & 59.32 \\
Cold start
& 63.54 & 47.19 & 61.24 \\
+ Acc reward
& 65.67 & 48.95 & 62.53 \\
+ Conf reward
& 66.93 & 49.50 & 63.41 \\
+ SD reward
& \textbf{67.78} & \textbf{50.35} & \textbf{64.07} \\
\bottomrule
\end{tabular*}
\end{wraptable}
\textbf{Reward components.}
Table~\ref{tab:ablation} presents a progressive ablation
of cold-start initialization and reward components at
20\% audio-visual token retention.
Cold-start initialization improves accuracy over random
selection by 1.97, 2.16, and 1.92 percentage points
on DailyOmni, WorldSense, and AVUTBench, respectively.
Policy optimization with the accuracy reward (Acc)
provides additional gains of 2.13, 1.76, and 1.29 points,
showing the benefit of downstream task feedback beyond
supervised initialization.
Adding the confidence reward (Conf) further raises
accuracy to 66.93\%, 49.50\%, and 63.41\%.
With the self-distillation reward (SD), the full OmniZPD
configuration achieves 67.78\%, 50.35\%, and 64.07\%,
respectively.
The final step isolates the contribution of
self-distillation while keeping both answer-level
rewards fixed.
The additional gains of 0.85, 0.85, and 0.66 points
indicate that intermediate predictions provide useful
feedback for token selection beyond answer correctness
and confidence.
\par


\begin{wraptable}[10]{r}{0.58\linewidth}
\centering
\caption{
Accuracy (\%) after ablating individual selector
components at 20\% retention.
}
\label{tab:selcomponents}

\footnotesize
\setlength{\tabcolsep}{2pt}
\renewcommand{\arraystretch}{1.18}

\begin{tabular*}{\linewidth}
{@{\extracolsep{\fill}}lccc@{}}
\toprule
\textbf{Variant}
& \textbf{DailyOmni}
& \textbf{WorldSense}
& \textbf{AVUTBench} \\
\midrule
No local context
& 66.98 & 49.81 & 63.83 \\
Separate heads
& 66.45 & 49.72 & 63.32 \\
No ratio encoding
& 67.32 & 50.00 & 63.91 \\
Full selector
& \textbf{67.78} & \textbf{50.35} & \textbf{64.07} \\
\bottomrule
\end{tabular*}
\end{wraptable}
\textbf{Selector components.}
Table~\ref{tab:selcomponents} examines the contribution
of each selector component while keeping the training
data, rewards, and optimization settings fixed.
Replacing the shared scoring head with two independent
heads of identical architecture causes the largest
drop on each benchmark.
Accuracy falls by 1.33 points on DailyOmni, 0.63 on
WorldSense, and 0.75 on AVUTBench.
Both heads still receive the same local audio-visual
context, so the comparison isolates parameter sharing
in the scoring head.
Removing the context pooled within each temporal bin
also reduces accuracy by 0.24--0.80 points.
In this variant, the shared head still receives the
query and individual token features, but it cannot
use neighboring tokens from the other modality to
score each candidate.
Finally, removing the retention-ratio encoding lowers
accuracy by 0.16--0.46 points even though the training
schedule and per-modality Top-$K$ budgets remain
unchanged.
Since both variants retain the same number of tokens
in each modality, the difference reflects how the
selector ranks candidates under a given budget.

\clearpage

\par
\endgroup

\clearpage


\subsection{Comparison of RL-Based Selection Objectives}
\label{sec:rl_objectives}

\begingroup
\setlength{\intextsep}{6pt}
\setlength{\columnsep}{10pt}
\captionsetup[table]{position=top,skip=6pt}

\begin{wraptable}[10]{r}{0.59\linewidth}
\centering
\caption{
Accuracy (\%) of adapted policy objectives at
20\% retention under a matched training budget.
}
\label{tab:rladapted}

\footnotesize
\setlength{\tabcolsep}{2pt}
\renewcommand{\arraystretch}{1.18}

\begin{tabular*}{\linewidth}
{@{\extracolsep{\fill}}lccc@{}}
\toprule
\textbf{Objective}
& \textbf{DailyOmni}
& \textbf{WorldSense}
& \textbf{AVUTBench} \\
\midrule
SCORE-inspired
& 65.10 & 48.79 & 62.15 \\
TSPO-inspired
& 65.45 & 49.03 & 62.32 \\
TOP-RL-inspired
& 64.72 & 48.66 & 61.71 \\
OmniZPD
& \textbf{67.78}
& \textbf{50.35}
& \textbf{64.07} \\
\bottomrule
\end{tabular*}
\end{wraptable}
We compare four training objectives for single-stage
audio-visual token selection.
We keep the frozen backbone, selector, cold start,
and training data fixed.
We match the number of updates and sampled selections
per input.
We adapt SCORE~\citep{wang2026dynamic} and
TSPO~\citep{tang2026tspo} using accuracy rewards
and group-relative updates.
We omit SCORE's sparsity term at fixed retention and
TSPO's temporal localization supervision.
For TOP-RL~\citep{wang2026top}, we retain the final task
reward and omit intermediate pruning rewards.
Table~\ref{tab:rladapted} shows that the TSPO-inspired
objective performs best among the three adaptations.
OmniZPD improves upon it by 2.33, 1.32, and 1.75
percentage points on DailyOmni, WorldSense, and AVUTBench,
respectively.
The mean gain of 1.80 points is relative to the TSPO
adaptation with the same selector and training budget,
under the fixed 20\% retention constraint.
\par
\endgroup


\subsection{Audio-Visual Evidence Retention}
\label{sec:evidence_retention}

\begingroup
\setlength{\intextsep}{6pt}
\setlength{\columnsep}{10pt}
\captionsetup[table]{position=top,skip=6pt}

\begin{wraptable}[12]{r}{0.54\linewidth}
\centering
\caption{
Visual and audio evidence recall (\%) at 20\% retention,
grouped by full-input answer correctness.
}
\label{tab:annotated}

\footnotesize
\setlength{\tabcolsep}{2pt}
\renewcommand{\arraystretch}{1.08}

\begin{tabular*}{\linewidth}
{@{\extracolsep{\fill}}llrr@{}}
\toprule
\textbf{Full input}
& \textbf{Reward}
& \textbf{Visual}
& \textbf{Audio} \\
\midrule
Correct
& Acc & 86.30 & 85.27 \\
($n=70$)
& Acc + Conf & 88.57 & 87.04 \\
& Acc + Conf + SD
& \textbf{95.31} & \textbf{92.54} \\
\midrule
Incorrect
& Acc & 60.46 & 58.36 \\
($n=20$)
& Acc + Conf & 63.07 & 59.36 \\
& Acc + Conf + SD
& \textbf{83.35} & \textbf{78.53} \\
\bottomrule
\end{tabular*}
\end{wraptable}
We examine whether self-distillation preserves evidence
for the correct answer even when the full-input model
answers incorrectly.
We select 30 questions from each of DailyOmni, WorldSense,
and AVUTBench that require both modalities.
Three annotators independently mark the supporting visual
regions and audio segments and resolve disagreements
through discussion.
We map the annotations to tokens by location and time.
For each modality, we compute the fraction of annotated
tokens retained per question and average it within each
group defined by full-input answer correctness.
Table~\ref{tab:annotated} shows that adding SD to Acc + Conf
increases visual and audio recall by 6.74 and 5.50
percentage points on the 70 correctly answered questions.
On the 20 remaining questions, visual recall rises from
63.07\% to 83.35\% and audio recall from 59.36\% to 78.53\%.
These results suggest that intermediate predictions can
guide evidence selection even when the final answer is wrong.
The estimate for the incorrect group is based on only
20 questions.
\par
\endgroup

\subsection{Efficiency Analysis}

\begin{wraptable}[13]{r}{0.62\textwidth}
\centering
\caption{
Efficiency comparison on OmniVideoBench.
}
\label{tab:efficiency}

\footnotesize
\setlength{\tabcolsep}{3pt}
\renewcommand{\arraystretch}{1.02}

\begin{adjustbox}{max width=\linewidth}
\begin{tabular}{@{}lcccc@{}}
\toprule
\textbf{Method}
& \textbf{AV Tokens} $\downarrow$
& \shortstack{\textbf{Effective}\\\textbf{Prompt}} $\downarrow$
& \shortstack{\textbf{Prefill}\\\textbf{Time (ms)}} $\downarrow$
& \shortstack{\textbf{Performance}\\\textbf{(\%)}} $\uparrow$ \\
\midrule
Full Tokens
& 10792 & 10932 & 1508.5 & 40.63 \\
\midrule
Random
& 3237 & 3378 & 626.3 & 34.18 \\
Uniform-T
& 3237 & 3378 & 620.6 & 36.84 \\
OmniZip
& 3200 & 3341 & 616.6 & \underline{38.14} \\
DASH
& 3327 & 3468 & 631.9 & 37.77 \\
OmniPrune
& 3238 & 3378 & 618.0 & 37.81 \\
OmniZPD
& \textbf{2159} & \textbf{2299}
& \textbf{540.3} & \textbf{38.96} \\
\bottomrule
\end{tabular}
\end{adjustbox}
\end{wraptable}
Table~\ref{tab:efficiency} compares input length, prefill
latency, and accuracy on OmniVideoBench.
OmniZPD reduces audio-visual tokens from 10792 to 2159
and total prompt length from 10932 to 2299 tokens.
Prefill latency decreases from 1508.5\,ms to 540.3\,ms,
yielding a $2.79\times$ prefill speedup over full inputs.
At the evaluated operating points, OmniZPD achieves
higher accuracy and lower prefill latency than all
reported compression baselines.
Compared with OmniZip, it uses 32.5\% fewer audio-visual
tokens and reduces prefill latency by 12.4\%, while
improving accuracy from 38.14\% to 38.96\%.
These results demonstrate that OmniZPD preserves
task performance more effectively with a smaller
token budget.

\subsection{Generalization Performance Analysis}

\begin{wraptable}[15]{r}{0.55\textwidth}
\centering
\caption{
Comparison on MiniCPM-o 4.5 at 30\% audio-visual token retention.
Full Tokens is the uncompressed reference.
Bold and underlined values mark the best and
second-best results among compression methods.
}
\label{tab:cross_backbone}

\small
\setlength{\tabcolsep}{3pt}
\renewcommand{\arraystretch}{1.05}

\begin{adjustbox}{max width=\linewidth}
\begin{tabular}{@{}lcccc@{}}
\toprule
\textbf{Method}
& \textbf{Retained}
& \textbf{DailyOmni}
& \textbf{WorldSense}
& \textbf{AVUTBench} \\
\midrule
Full Tokens
& 100\% & 77.53 & 51.94 & 71.72 \\
\midrule
Random
& 30\% & 67.35 & 47.01 & 64.59 \\
OmniZip
& 30\% & \underline{71.99} & 48.83 & \underline{67.94} \\
DASH
& 30\% & 71.10 & 49.24 & 66.80 \\
OmniRefine
& 30\% & 69.72 & \underline{50.35} & 65.77 \\
OmniZPD
& 30\% & \textbf{73.61} & \textbf{51.05} & \textbf{69.49} \\
\bottomrule
\end{tabular}
\end{adjustbox}
\end{wraptable}
To evaluate cross-architecture generalizability, we train the OmniZPD selector on MiniCPM-o 4.5\citep{cui2026minicpm}. As shown in Table\ref{tab:cross_backbone}, at a 30\% audio-visual token retention rate, OmniZPD consistently outperforms all baselines across three benchmarks. Notably, it surpasses the strongest competitor, OmniZip, by absolute margins of +1.62\% (73.61\% vs. 71.99\%) on DailyOmni and +1.55\% (69.49\% vs. 67.94\%) on AVUTBench. Furthermore, on WorldSense, OmniZPD achieves 51.05\%, narrowing the performance gap to the uncompressed full-token baseline (51.94\%) to less than 1\%. These results confirm that our self-distillation reward is model-agnostic, highlighting OmniZPD as a universally applicable optimization pipeline for diverse multimodal large language models.

\subsection{Qualitative Analysis}
\begin{figure}[t]
    \centering
    \includegraphics[width=0.8\linewidth]{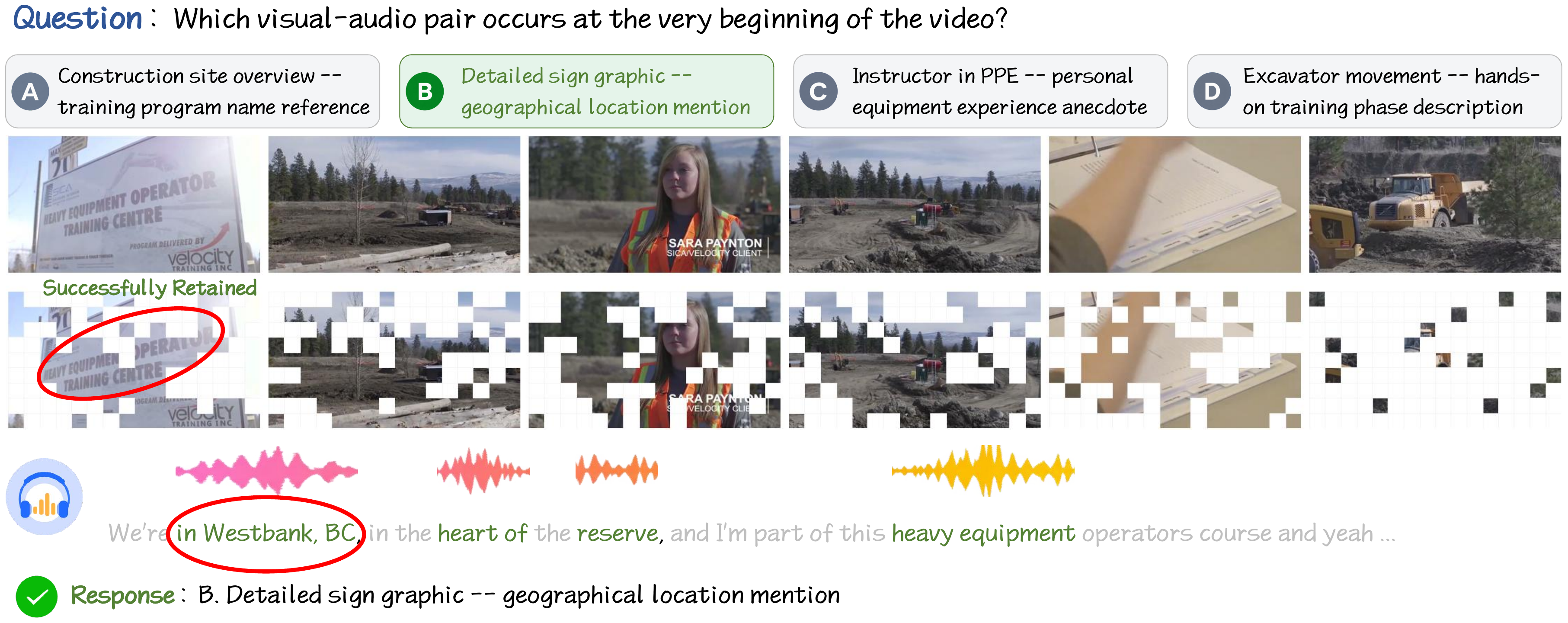}
    \caption{
    Qualitative visualization of OmniZPD token selection. White patches indicate discarded visual tokens, and gray transcript text marks discarded audio segments.
OmniZPD retained query-relevant and complementary audio-visual evidence and removed redundant information.
    }
    \label{fig:qualitative}
\end{figure}
Fig.~\ref{fig:qualitative} illustrates OmniZPD's token
selection for a question about the beginning of a video.
OmniZPD retains visual patches containing the signboard
(``HEAVY EQUIPMENT OPERATOR TRAINING CENTRE'') while
discarding many background patches.
In the audio stream, it preserves the location mention
(``in Westbank, BC'') while removing less relevant
audio tokens.
Together, the retained sign and spoken location provide
complementary evidence for option \textbf{B}.
This case demonstrates that OmniZPD effectively suppresses modality-wise redundancy while preserving reasoning-critical evidence to guarantee reliable prediction. More visualizations in Appendix.

\section{Conclusion}
In conclusion, we present \textbf{OmniZPD}, an RL-driven token compression framework designed to accelerate Thinking OmniLLMs without sacrificing reasoning fidelity. Unlike heuristic pruning methods, OmniZPD employs a unified, ratio-conditioned selector optimized via a combination of task rewards and self-distillation feedback. This design not only dynamically balances audio-visual token budgets across modalities but also enforces consistent intermediate reasoning trajectories between full and compressed inputs. Empirical evaluations across multiple omni-modal benchmarks confirm the superiority of our approach. Notably, OmniZPD delivers a substantial 2.79× prefill speedup and retains 91.8\% of the original accuracy using only 20\% of the audio-visual tokens, offering a practical and scalable solution for efficient omni-modal reasoning.

\subsection*{AI Use Statement}

Generative AI tools were used only as auxiliary tools for literature search and summarization, language editing, figure preparation, reference organization, and selected software-development tasks. The research questions, core methodology, model architecture, reward design, experimental setup, analysis, and conclusions were developed by the authors. AI-assisted outputs were manually reviewed and verified before inclusion in the manuscript. The authors take full responsibility for all content, results, and scientific claims presented in this work.

\bibliography{iclr2027_conference}

@article{li2024baichuan,
  title={Baichuan-omni technical report},
  author={Li, Yadong and Sun, Haoze and Lin, Mingan and Li, Tianpeng and Dong, Guosheng and Zhang, Tao and Ding, Bowen and Song, Wei and Cheng, Zhenglin and Huo, Yuqi and others},
  journal={arXiv preprint arXiv:2410.08565},
  year={2024}
}

@article{xu2025qwen3,
  title={Qwen3-omni technical report},
  author={Xu, Jin and Guo, Zhifang and Hu, Hangrui and Chu, Yunfei and Wang, Xiong and He, Jinzheng and Wang, Yuxuan and Shi, Xian and He, Ting and Zhu, Xinfa and others},
  journal={arXiv preprint arXiv:2509.17765},
  year={2025}
}

@inproceedings{ye2026omnivinci,
  title={Omnivinci: Enhancing architecture and data for omni-modal understanding llm},
  author={Ye, Hanrong and Yang, Chao-Han Huck and Goel, Arushi and Huang, Wei and Wan, Zhen and Tian, Jinchuan and Cheng, An-Chieh and Zhu, Ligeng and Su, Yuanhang and Lou, Yuming and others},
  booktitle={International Conference on Learning Representations},
  volume={2026},
  pages={56101--56138},
  year={2026}
}

@inproceedings{yang2025visionzip,
  title={Visionzip: Longer is better but not necessary in vision language models},
  author={Yang, Senqiao and Chen, Yukang and Tian, Zhuotao and Wang, Chengyao and Li, Jingyao and Yu, Bei and Jia, Jiaya},
  booktitle={2025 IEEE/CVF Conference on Computer Vision and Pattern Recognition (CVPR)},
  pages={19792--19802},
  year={2025},
  organization={IEEE}
}

@inproceedings{tao2025dycoke,
  title={Dycoke: Dynamic compression of tokens for fast video large language models},
  author={Tao, Keda and Qin, Can and You, Haoxuan and Sui, Yang and Wang, Huan},
  booktitle={2025 IEEE/CVF Conference on Computer Vision and Pattern Recognition (CVPR)},
  pages={18992--19001},
  year={2025},
  organization={IEEE}
}

@inproceedings{tao2026omnizip,
  title={Omnizip: Audio-guided dynamic token compression for fast omnimodal large language models},
  author={Tao, Keda and Shao, Kele and Yu, Bohan and Wang, Weiqiang and Liu, Jian and Wang, Huan},
  booktitle={Proceedings of the IEEE/CVF Conference on Computer Vision and Pattern Recognition},
  pages={17682--17692},
  year={2026}
}

@inproceedings{chen2024image,
  title={An image is worth 1/2 tokens after layer 2: Plug-and-play inference acceleration for large vision-language models},
  author={Chen, Liang and Zhao, Haozhe and Liu, Tianyu and Bai, Shuai and Lin, Junyang and Zhou, Chang and Chang, Baobao},
  booktitle={European Conference on Computer Vision},
  pages={19--35},
  year={2024},
  organization={Springer}
}

@article{bolya2022token,
  title={Token merging: Your vit but faster},
  author={Bolya, Daniel and Fu, Cheng-Yang and Dai, Xiaoliang and Zhang, Peizhao and Feichtenhofer, Christoph and Hoffman, Judy},
  journal={arXiv preprint arXiv:2210.09461},
  year={2022}
}

@article{zhong2026omni,
  title={Omni-Prune: Query-Aware Unified Token Pruning for Efficient Omnimodal Large Language Models},
  author={Zhong, Yiming and Nie, Chang and Shan, Caifeng},
  journal={arXiv preprint arXiv:2607.23445},
  year={2026}
}

@inproceedings{tang2026tspo,
  title={Tspo: Temporal sampling policy optimization for long-form video language understanding},
  author={Tang, Canhui and Han, Zifan and Sun, Hongbo and Zhou, Sanping and Zhang, Xuchong and Wei, Xin and Yuan, Ye and Zhang, Huayu and Xu, Jinglin and Sun, Hao},
  booktitle={Proceedings of the AAAI Conference on Artificial Intelligence},
  volume={40},
  number={11},
  pages={9368--9376},
  year={2026}
}

@article{wang2026dynamic,
  title={Dynamic token compression for efficient video understanding through reinforcement learning},
  author={Wang, Shida and Hua, YongXiang and Tao, Zhou and Cao, Haoyu and Xu, Linli},
  journal={arXiv preprint arXiv:2603.26365},
  year={2026}
}

@inproceedings{yu2025frame,
  title={Frame-voyager: Learning to query frames for video large language models},
  author={Yu, Sicheng and Jin, Chengkai and Wang, Huanyu and Chen, Zhenghao and Jin, Sheng and Zuo, Zhongrong and Xu, Xiaolei and Sun, Zhenbang and Zhang, Bingni and Wu, Jiawei and others},
  booktitle={International Conference on Learning Representations},
  volume={2025},
  pages={84154--84179},
  year={2025}
}

@inproceedings{wang2026top,
  title={TOP-RL: Task-Optimized Progressive Token Pruning with Reinforcement Learning for Vision Language Models},
  author={Wang, Hengyi and Xie, Weiying and Jiang, Hui and Wei, Yaotao and Jiang, Kai and Cao, Mingxiang and Hao, Chenhe and Fang, Leyuan},
  booktitle={Proceedings of the AAAI Conference on Artificial Intelligence},
  volume={40},
  number={18},
  pages={15824--15832},
  year={2026}
}

@inproceedings{lee2026refocus,
  title={Refocus: Reinforcement-guided frame optimization for contextual understanding},
  author={Lee, Hosu and Kim, Junho and Kim, Hyunjun and Ro, Yong Man},
  booktitle={Proceedings of the IEEE/CVF Conference on Computer Vision and Pattern Recognition},
  pages={8291--8302},
  year={2026}
}

@article{zhou2025daily,
  title={Daily-omni: Towards audio-visual reasoning with temporal alignment across modalities},
  author={Zhou, Ziwei and Wang, Rui and Wu, Zuxuan and Jiang, Yu-Gang},
  journal={arXiv preprint arXiv:2505.17862},
  year={2025}
}

@inproceedings{hong2026worldsense,
  title={Worldsense: Evaluating real-world omnimodal understanding for multimodal llms},
  author={Hong, Jack and Yan, Shilin and Cai, Jiayin and Jiang, Xiaolong and Hu, Yao and Xie, Weidi},
  booktitle={International Conference on Learning Representations},
  volume={2026},
  pages={52423--52443},
  year={2026}
}

@inproceedings{yang2025audio,
  title={Audio-centric video understanding benchmark without text shortcut},
  author={Yang, Yudong and Zhuang, Jimin and Sun, Guangzhi and Tang, Changli and Li, Yixuan and Li, Peihan and Jiang, Yifan and Li, Wei and Ma, Zejun and Zhang, Chao},
  booktitle={Proceedings of the 2025 Conference on Empirical Methods in Natural Language Processing},
  pages={6580--6598},
  year={2025}
}

@inproceedings{fu2025video,
  title={Video-mme: The first-ever comprehensive evaluation benchmark of multi-modal llms in video analysis},
  author={Fu, Chaoyou and Dai, Yuhan and Luo, Yongdong and Li, Lei and Ren, Shuhuai and Zhang, Renrui and Wang, Zihan and Zhou, Chenyu and Shen, Yunhang and Zhang, Mengdan and others},
  booktitle={2025 IEEE/CVF Conference on Computer Vision and Pattern Recognition (CVPR)},
  pages={24108--24118},
  year={2025},
  organization={IEEE}
}

@inproceedings{li2026omnivideobench,
  title={Omnivideobench: Towards audio-visual understanding evaluation for omni mllms},
  author={Li, Caorui and Chen, Yu and Ji, Yiyan and Xu, Jin and Cui, Zhenyu and Li, Shihao and Zhang, Yuanxing and Song, Zhenghao and Zhang, Dingling and He, Ying and others},
  booktitle={International Conference on Learning Representations},
  volume={2026},
  pages={138214--138236},
  year={2026}
}

@article{cai2026omnivideo,
  title={OmniVideo-100K: A Dataset for Audio-Visual Reasoning through Structured Scripts and Evidence Chains},
  author={Cai, Xinyue and Fu, Chaoyou and Zhang, Yi-Fan and He, Ran and Shan, Caifeng},
  journal={arXiv preprint arXiv:2606.14702},
  year={2026}
}

@inproceedings{zhang2025q,
  title={Q-frame: Query-aware frame selection and multi-resolution adaptation for video-llms},
  author={Zhang, Shaojie and Yang, Jiahui and Yin, Jianqin and Luo, Zhenbo and Luan, Jian},
  booktitle={Proceedings of the IEEE/CVF International Conference on Computer Vision},
  pages={22056--22065},
  year={2025}
}

@article{sun2025video,
  title={video-salmonn-o1: Reasoning-enhanced audio-visual large language model},
  author={Sun, Guangzhi and Yang, Yudong and Zhuang, Jimin and Tang, Changli and Li, Yixuan and Li, Wei and Ma, Zejun and Zhang, Chao},
  journal={arXiv preprint arXiv:2502.11775},
  year={2025}
}

@article{team2026qwen3,
  title={Qwen3. 5-omni technical report},
  author={Team, Qwen},
  journal={arXiv preprint arXiv:2604.15804},
  year={2026}
}

@inproceedings{gongechoingpixels,
  title={EchoingPixels: Aliasing-Resistant Joint Token Reduction for Audio-Visual LLMs},
  author={Gong, Chao and Wang, Depeng and Wei, Zhipeng and Guo, Ya and Zhu, Huijia and Chen, Jingjing},
  booktitle={Forty-third International Conference on Machine Learning}
}

@inproceedings{wangomnifit,
  title={OmniFit: Bridging Modalities via Layer-Adaptive Token Compression for Omnimodal Large Language Models},
  author={Wang, Zining and Yuan, Zhihang and Zhai, Yingjie and Li, Wenshuo and Shu, Han and Gong, Ruihao and Guo, Jinyang and Liu, Xianglong},
  booktitle={Forty-third International Conference on Machine Learning}
}

@article{ding2026omnisift,
  title={Omnisift: Modality-asymmetric token compression for efficient omni-modal large language models},
  author={Ding, Yue and Ji, Yiyan and Li, Jungang and Liu, Xuyang and Chen, Xinlong and Wu, Junfei and Li, Bozhou and Zeng, Bohan and Shi, Yang and Guan, Yushuo and others},
  journal={arXiv preprint arXiv:2602.04804},
  year={2026}
}

@article{li2026dash,
  title={Dash: Dynamic audio-driven semantic chunking for efficient omnimodal token compression},
  author={Li, Bingzhou and Huang, Tao},
  journal={arXiv preprint arXiv:2603.15685},
  year={2026}
}

@article{deng2026omnirefine,
  title={OmniRefine: Alignment-Aware Cooperative Compression for Efficient Omnimodal Large Language Models},
  author={Deng, Yuchen and Cai, Zidang and Zheng, Hai-Tao and Wang, Jie and Yang, Feidiao and Han, Yuxing},
  journal={arXiv preprint arXiv:2605.12056},
  year={2026}
}

@article{zhang2024sparsevlm,
  title={Sparsevlm: Visual token sparsification for efficient vision-language model inference},
  author={Zhang, Yuan and Fan, Chun-Kai and Ma, Junpeng and Zheng, Wenzhao and Huang, Tao and Cheng, Kuan and Gudovskiy, Denis and Okuno, Tomoyuki and Nakata, Yohei and Keutzer, Kurt and others},
  journal={arXiv preprint arXiv:2410.04417},
  year={2024}
}

@inproceedings{yang2025topv,
  title={Topv: Compatible token pruning with inference time optimization for fast and low-memory multimodal vision language model},
  author={Yang, Cheng and Sui, Yang and Xiao, Jinqi and Huang, Lingyi and Gong, Yu and Li, Chendi and Yan, Jinghua and Bai, Yu and Sadayappan, Ponnuswamy and Hu, Xia and others},
  booktitle={2025 IEEE/CVF Conference on Computer Vision and Pattern Recognition (CVPR)},
  pages={19803--19813},
  year={2025},
  organization={IEEE}
}

@inproceedings{alvar2025divprune,
  title={Divprune: Diversity-based visual token pruning for large multimodal models},
  author={Alvar, Saeed Ranjbar and Singh, Gursimran and Akbari, Mohammad and Zhang, Yong},
  booktitle={2025 IEEE/CVF Conference on Computer Vision and Pattern Recognition (CVPR)},
  pages={9392--9401},
  year={2025},
  organization={IEEE}
}

@article{shi2023crossget,
  title={Crossget: Cross-guided ensemble of tokens for accelerating vision-language transformers},
  author={Shi, Dachuan and Tao, Chaofan and Rao, Anyi and Yang, Zhendong and Yuan, Chun and Wang, Jiaqi},
  journal={arXiv preprint arXiv:2305.17455},
  year={2023}
}

@inproceedings{ye2025atp,
  title={Atp-llava: Adaptive token pruning for large vision language models},
  author={Ye, Xubing and Gan, Yukang and Ge, Yixiao and Zhang, Xiao-Ping and Tang, Yansong},
  booktitle={2025 IEEE/CVF Conference on Computer Vision and Pattern Recognition (CVPR)},
  pages={24972--24982},
  year={2025},
  organization={IEEE}
}

@article{shen2024longvu,
  title={Longvu: Spatiotemporal adaptive compression for long video-language understanding},
  author={Shen, Xiaoqian and Xiong, Yunyang and Zhao, Changsheng and Wu, Lemeng and Chen, Jun and Zhu, Chenchen and Liu, Zechun and Xiao, Fanyi and Varadarajan, Balakrishnan and Bordes, Florian and others},
  journal={arXiv preprint arXiv:2410.17434},
  year={2024}
}

@article{shao2026holitom,
  title={Holitom: Holistic token merging for fast video large language models},
  author={Shao, Kele and Tao, Keda and Qin, Can and You, Haoxuan and Sui, Yang and Wang, Huan},
  journal={Advances in Neural Information Processing Systems},
  volume={38},
  pages={135547--135570},
  year={2026}
}

@inproceedings{liu2025video,
  title={Video compression commander: Plug-and-play inference acceleration for video large language models},
  author={Liu, Xuyang and Wang, Yiyu and Ma, Junpeng and Zhang, Linfeng},
  booktitle={Proceedings of the 2025 Conference on Empirical Methods in Natural Language Processing},
  pages={1910--1924},
  year={2025}
}

@inproceedings{liu2025hybrid,
  title={Hybrid-level instruction injection for video token compression in multi-modal large language models},
  author={Liu, Zhihang and Xie, Chen-Wei and Li, Pandeng and Zhao, Liming and Tang, Longxiang and Zheng, Yun and Liu, Chuanbin and Xie, Hongtao},
  booktitle={2025 IEEE/CVF Conference on Computer Vision and Pattern Recognition (CVPR)},
  pages={8568--8578},
  year={2025},
  organization={IEEE}
}

@inproceedings{hu2025m,
  title={M-llm based video frame selection for efficient video understanding},
  author={Hu, Kai and Gao, Feng and Nie, Xiaohan and Zhou, Peng and Tran, Son and Neiman, Tal and Wang, Lingyun and Shah, Mubarak and Hamid, Raffay and Yin, Bing and others},
  booktitle={2025 IEEE/CVF Conference on Computer Vision and Pattern Recognition (CVPR)},
  pages={13702--13712},
  year={2025},
  organization={IEEE}
}

@article{tan2026self,
  title={Self-Supervised On-Policy Distillation for Reasoning Language Models},
  author={Tan, Zhiquan and Hong, Yinrong},
  journal={arXiv preprint arXiv:2605.17497},
  year={2026}
}

@inproceedings{zhang2026fast,
  title={Fast and effective on-policy distillation from reasoning prefixes},
  author={Zhang, Dongxu and Yang, Zhichao and Janghorbani, Sepehr and Han, Jun and Ressler II, Andrew and Qian, Qian and Lyng, Gregory D and Batra, Sanjit Singh and Tillman, Robert E},
  booktitle={Findings of the Association for Computational Linguistics: ACL 2026},
  pages={25553--25569},
  year={2026}
}

@inproceedings{kool2019stochastic,
  title={Stochastic beams and where to find them: The gumbel-top-k trick for sampling sequences without replacement},
  author={Kool, Wouter and Van Hoof, Herke and Welling, Max},
  booktitle={International conference on machine learning},
  pages={3499--3508},
  year={2019},
  organization={PMLR}
}

@article{plackett1975analysis,
  title={The analysis of permutations},
  author={Plackett, Robin L},
  journal={Journal of the Royal Statistical Society Series C: Applied Statistics},
  volume={24},
  number={2},
  pages={193--202},
  year={1975},
  publisher={Oxford University Press}
}

@inproceedings{ahmadian2024back,
  title={Back to basics: Revisiting REINFORCE-style optimization for learning from human feedback in LLMs},
  author={Ahmadian, Arash and Cremer, Chris and Gall{\'e}, Matthias and Fadaee, Marzieh and Kreutzer, Julia and Pietquin, Olivier and {\"U}st{\"u}n, Ahmet and Hooker, Sara},
  booktitle={Proceedings of the 62nd Annual Meeting of the Association for Computational Linguistics (Volume 1: Long Papers)},
  pages={12248--12267},
  year={2024}
}

@article{loshchilov2017decoupled,
  title={Decoupled weight decay regularization},
  author={Loshchilov, Ilya and Hutter, Frank},
  journal={arXiv preprint arXiv:1711.05101},
  year={2017}
}

@article{cui2026minicpm,
  title={Minicpm-o 4.5: Towards real-time full-duplex omni-modal interaction},
  author={Cui, Junbo and Xu, Bokai and Wang, Chongyi and Yu, Tianyu and Sun, Weiyue and Xu, Yingjing and Wang, Tianran and He, Zhihui and Ma, Wenshuo and Cai, Tianchi and others},
  journal={arXiv preprint arXiv:2604.27393},
  year={2026}
}

@article{hurst2024gpt,
  title={Gpt-4o system card},
  author={Hurst, Aaron and Lerer, Adam and Goucher, Adam P and Perelman, Adam and Ramesh, Aditya and Clark, Aidan and Ostrow, AJ and Welihinda, Akila and Hayes, Alan and Radford, Alec and others},
  journal={arXiv preprint arXiv:2410.21276},
  year={2024}
}

@article{liu2026ovibench,
  title={OVIBench: Benchmarking Online Video Question Answering under Interruption},
  author={Liu, Naiming and Wu, Zhiheng and Wang, Shuning and Zhang, Tie and Liu, Bowen and Wang, Tong},
  journal={arXiv preprint arXiv:2608.22279},
  year={2026}
}

@article{wu2026see,
  title={See Further, Think Deeper: Advancing VLM's Reasoning Ability with Low-level Visual Cues and Reflection},
  author={Wu, Zhiheng and Wang, Tong and Wang, Shuning and Liu, Naiming and Zhang, Yumeng},
  journal={arXiv preprint arXiv:2604.24339},
  year={2026}
}

@inproceedings{kulkarni2026avatar,
  title={Avatar: Reinforcement learning to see, hear, and reason over video},
  author={Kulkarni, Yogesh and Fazli, Pooyan},
  booktitle={Proceedings of the IEEE/CVF Conference on Computer Vision and Pattern Recognition},
  pages={7912--7922},
  year={2026}
}

@article{du2026appo,
  title={APPO: Attention-guided Perception Policy Optimization for Video Reasoning},
  author={Du, Henghui and Zhou, Chang and Chen, Xi and Hu, Di},
  journal={arXiv preprint arXiv:2602.23823},
  year={2026}
}

@inproceedings{gu2024minillm,
  title={Minillm: Knowledge distillation of large language models},
  author={Gu, Yuxian and Dong, Li and Wei, Furu and Huang, Minlie},
  booktitle={International Conference on Learning Representations},
  volume={2024},
  pages={32694--32717},
  year={2024}
}

@inproceedings{cideron2025diversity,
  title={Diversity-rewarded cfg distillation},
  author={Cideron, Geoffrey and Agostinelli, Andrea and Ferret, Johan and Girgin, Sertan and Elie, Romuald and Bachem, Olivier and Perrin, Sarah and Ram{\'e}, Alexandre},
  booktitle={International Conference on Learning Representations},
  volume={2025},
  pages={66277--66299},
  year={2025}
}

@inproceedings{xu2025speculative,
  title={Speculative knowledge distillation: Bridging the teacher-student gap through interleaved sampling},
  author={Xu, Wenda and Han, Rujun and Wang, Zifeng and Le, Long and Madeka, Dhruv and Li, Lei and Wang, William and Agarwal, Rishabh and Lee, Chen-Yu and Pfister, Tomas},
  booktitle={International Conference on Learning Representations},
  volume={2025},
  pages={64616--64646},
  year={2025}
}

@inproceedings{lu2025piper,
  title={PIPER: Benchmarking and prompting event reasoning boundary of LLMs via debiasing-distillation enhanced tuning},
  author={Lu, Zhicong and Tian, Changyuan and Li, Peiguang and Jin, Li and Wang, Sirui and Jia, Wei and Shen, Ying and Xu, Guangluan},
  booktitle={Proceedings of the 63rd Annual Meeting of the Association for Computational Linguistics (Volume 1: Long Papers)},
  pages={28591--28613},
  year={2025}
}

@inproceedings{agarwal2024policy,
  title={On-policy distillation of language models: Learning from self-generated mistakes},
  author={Agarwal, Rishabh and Vieillard, Nino and Zhou, Yongchao and Stanczyk, Piotr and Ramos Garea, Sabela and Geist, Matthieu and Bachem, Olivier},
  booktitle={International Conference on Learning Representations},
  volume={2024},
  pages={21246--21263},
  year={2024}
}

@inproceedings{kim2025cosmos,
  title={Cosmos: Cross-modality self-distillation for vision language pre-training},
  author={Kim, Sanghwan and Xiao, Rui and Georgescu, Mariana-Iuliana and Alaniz, Stephan and Akata, Zeynep},
  booktitle={2025 IEEE/CVF Conference on Computer Vision and Pattern Recognition (CVPR)},
  pages={14690--14700},
  year={2025},
  organization={IEEE}
}

@inproceedings{feng2025align,
  title={Align-kd: Distilling cross-modal alignment knowledge for mobile vision-language large model enhancement},
  author={Feng, Qianhan and Li, Wenshuo and Lin, Tong and Chen, Xinghao},
  booktitle={2025 IEEE/CVF Conference on Computer Vision and Pattern Recognition (CVPR)},
  pages={4178--4188},
  year={2025},
  organization={IEEE}
}

@inproceedings{jang2025vl2lite,
  title={Vl2lite: Task-specific knowledge distillation from large vision-language models to lightweight networks},
  author={Jang, Jinseong and Ma, Chunfei and Lee, Byeongwon},
  booktitle={2025 IEEE/CVF Conference on Computer Vision and Pattern Recognition (CVPR)},
  pages={30073--30083},
  year={2025},
  organization={IEEE}
}
\bibliographystyle{iclr2027_conference}

\clearpage
\newif\ifomniappendixstandalone
\ifdefined\appendix
\omniappendixstandalonefalse
\else
\omniappendixstandalonetrue
\documentclass{article}
\usepackage[T1]{fontenc}
\usepackage{iclr2027_conference,times}
\usepackage{amsmath,amssymb,bm}
\usepackage{hyperref}
\usepackage{url}
\usepackage{booktabs}
\usepackage{array}
\usepackage{makecell}
\usepackage{graphicx}
\usepackage[normalem]{ulem}
\usepackage{adjustbox}
\usepackage{caption}
\usepackage{algorithm}
\usepackage{algpseudocode}

\begin{document}
\fi

\appendix

\section{Cold-Start Rule-Based Initialization}
\label{app:cold_start}

Before policy optimization, we initialize the token selector using pseudo-labels generated by a rule-based procedure. Specifically, the selection results of four existing audio-visual token compression methods, OmniZip, DASH, OmniRefine, and OmniPrune, are aggregated to construct token-level selection targets for cold-start training.

For modality $m\in\{a,v\}$, where $a$ and $v$ denote audio and video, respectively, we denote the candidate tokens by $X^m=\{x_j^m\}_{j=1}^{N_m}$, with $N_m$ being the number of tokens in modality $m$. Given a target retention ratio $r$, the corresponding token budget is
\begin{equation}
    K_m=\max\{1,\min(N_m,\operatorname{round}(rN_m))\},
    \label{eq:app_modality_budget}
\end{equation}
which specifies the number of tokens retained from modality $m$.

Each baseline method $b$ is evaluated under the same $K_m$-token budget. For the $j$-th token of modality $m$, its binary keep indicator is defined as
\begin{equation}
    y_{j,b}^m\in\{0,1\},
\end{equation}
where $y_{j,b}^m=1$ indicates that method $b$ retains the token and $y_{j,b}^m=0$ otherwise. For methods that natively use an adaptive token budget, the selection result is adjusted to the common $K_m$-token budget according to the method-specific token-importance ordering before pseudo-label construction. This ensures that all methods contribute their selections under the same compression budget.

The number of baseline methods retaining token $j$ is computed as
\begin{equation}
    c_j^m=\sum_{b\in\mathcal B}y_{j,b}^m,
    \qquad
    \mathcal B=
    \{\text{OmniZip},\text{DASH},
    \text{OmniRefine},\text{OmniPrune}\}.
    \label{eq:app_vote_count}
\end{equation}
The resulting vote count satisfies $c_j^m\in\{0,1,2,3,4\}$, with larger values indicating stronger agreement among the baseline compression methods that token $j$ should be retained.

To obtain a deterministic ordering when multiple tokens receive the same vote count, we use an auxiliary tie-breaking score $q_j^m$. When continuous token-importance scores are available, the scores produced by each baseline are first normalized and then summed to obtain $q_j^m$. If such scores are unavailable, we set $q_j^m=0$ and use the original token index $j$ as the final deterministic tie breaker.

All candidate tokens in modality $m$ are ranked using the lexicographic key $(c_j^m,q_j^m,-j)$, and the top $K_m$ tokens form the cold-start pseudo-label set
\begin{equation}
    S_m^{\mathrm{cold}}
    =
    \operatorname{TopK}_{j\in\{1,\ldots,N_m\}}
    \bigl(c_j^m,q_j^m,-j;K_m\bigr),
    \qquad
    |S_m^{\mathrm{cold}}|=K_m.
    \label{eq:app_vote_selection}
\end{equation}
This procedure aggregates the selections of multiple existing compression methods into a unified supervision signal under a fixed token budget.

The resulting pseudo-labels are used to initialize the OmniZPD selector through supervised training. Within each modality, tokens in $S_m^{\mathrm{cold}}$ are treated as positive samples, while the remaining tokens are treated as negative samples. During training, positive-negative token pairs are randomly sampled and optimized with a pairwise ranking objective:
\begin{equation}
    \mathcal{L}_{\mathrm{cold}}
    =
    \operatorname{mean}
    \left[
    \max
    \left(
    0,\,
    \delta-\tilde{s}_{p}^{m}+\tilde{s}_{n}^{m}
    \right)
    \right],
    \label{eq:app_cold_start_loss}
\end{equation}
where $\tilde{s}_{p}^{m}$ and $\tilde{s}_{n}^{m}$ denote the selector scores of a positive and a negative token, respectively, and $\delta$ is the ranking margin. This objective encourages the selector to assign higher importance scores to tokens selected by the pseudo-labeler, providing a meaningful initialization before policy optimization. During cold-start training, only the selector parameters are updated, while the OmniLLM backbone remains frozen.

All text tokens are preserved throughout cold-start initialization and are not subject to compression. The selected audio and video tokens are restored to their original temporal order before being passed to the frozen OmniLLM. This stage provides a stable initialization for the selector and avoids starting policy optimization from a completely random token-selection policy.

\section{Policy Optimization with Self-Distillation}
\label{app:policy_algorithm}

Algorithm~\ref{alg:policy_optimization} summarizes the complete training
procedure of OmniZPD, including token-subset sampling, reward computation,
and RLOO-based policy optimization.

\begin{algorithm}[t]
\caption{OmniZPD Policy Optimization with Self-Distillation}
\label{alg:policy_optimization}
\small
\begin{algorithmic}

\Require Training set $\mathcal{D}$, frozen OmniLLM $\mathcal{M}$,
initialized selector $\pi_{\theta}$, group size $G$
\Ensure Optimized selector $\pi_{\theta}$

\For{each training step $s$}
    \State Sample an example $(X,q,y^\star)\sim\mathcal{D}$
    \State $r \gets \operatorname{RetentionSchedule}(s)$,
    \quad $T \gets \operatorname{TemperatureSchedule}(s)$

    \Statex
    \Statex \textbf{Rollout and Reward Computation}

    \For{$i=1,\ldots,G$}
        \State Sample ordered token selections
        $\omega_i=(\omega_i^a,\omega_i^v)$
        using modality-wise Gumbel Top-$K$.
        
        \State $X_i^{c} \gets \operatorname{Compress}(X,\omega_i)$
        \State $(u_i,\hat{y}_i)
        \gets \mathcal{M}(X_i^{c},q)$

        \Statex
        \Statex \hspace{\algorithmicindent}\textit{Answer correctness reward}
        \State
        $R_i^{\mathrm{acc}}
        \gets
        \begin{cases}
        +1, & \hat{y}_i=y^\star,\\
        -1, & \text{otherwise}
        \end{cases}$

        \Statex
        \Statex \hspace{\algorithmicindent}\textit{Answer confidence reward}
        \State
        $\Delta_i
        \gets
        \log p_i(y^\star)
        -
        \log
        \displaystyle\sum_{y\neq y^\star} p_i(y)$
        \State
        $R_i^{\mathrm{conf}}
        \gets
        \tanh\!\left(
        \Delta_i
        \right)$

        \Statex
        \Statex \hspace{\algorithmicindent}\textit{Self-distillation reward}
        \State Extract the reasoning prefix
        $u_i=(u_{i,1},\ldots,u_{i,L_i})$
        before the final-answer marker

        \For{$t=1,\ldots,L_i$}
            \State
            $p_{i,t}^{T}
            \gets
            \mathcal{M}
            (\cdot\mid X,q,u_{i,<t})$
            \Comment{full input}
            \State
            $p_{i,t}^{S}
            \gets
            \mathcal{M}
            (\cdot\mid X_i^{c},q,u_{i,<t})$
            \Comment{compressed input}
        \EndFor

        \State
        $D_i
        \gets
        \dfrac{1}{L_i}
        \displaystyle\sum_{t=1}^{L_i}
        D_{\mathrm{KL}}
        \!\left(
        p_{i,t}^{T}\,\|\,p_{i,t}^{S}
        \right)$

        \State
        $R_i^{\mathrm{sd}}
        \gets
        2\exp\!\left(-D_i/\tau_{\mathrm{sd}}\right)-1$

        \Statex
        \Statex \hspace{\algorithmicindent}\textit{Unified reward}
        \State
        $R_i
        \gets
        \lambda_{\mathrm{acc}}R_i^{\mathrm{acc}}
        +
        \lambda_{\mathrm{conf}}R_i^{\mathrm{conf}}
        +
        \lambda_{\mathrm{sd}}R_i^{\mathrm{sd}}$
    \EndFor

    \Statex
    \Statex \textbf{RLOO Policy Update}

    \For{$i=1,\ldots,G$}
        \State
        $A_i
        \gets
        R_i
        -
        \dfrac{1}{G-1}
        \displaystyle\sum_{j\neq i}R_j$

        \State Replay the sampled action $\omega_i$ and compute
        $\log\pi_{\theta}(\omega_i\mid X,q,r)$
    \EndFor

    \State
    $\mathcal{L}_{\mathrm{policy}}
    \gets
    -\dfrac{1}{G}
    \displaystyle\sum_{i=1}^{G}
    \operatorname{sg}(A_i)
    \dfrac{
        \log\pi_{\theta}(\omega_i\mid X,q,r)
    }{
        K_a+K_v
    }$

    \State
    $\theta
    \gets
    \theta
    -
    \eta\nabla_{\theta}
    \mathcal{L}_{\mathrm{policy}}$

\EndFor

\State \Return $\pi_{\theta}$

\end{algorithmic}
\end{algorithm}

\section{Additional Generalization Results on MiniCPM-o 4.5}
\label{app:minicpm_results}

We further evaluate the cross-backbone generalization of OmniZPD on MiniCPM-o 4.5 at 10\% and 20\% audio-visual token retention ratios. As shown in Table~\ref{tab:app_minicpm_budgets}, OmniZPD consistently achieves the best performance among all compressed methods on DailyOmni, WorldSense, and AVUTBench at both retention ratios. The advantage is preserved under both aggressive and moderate compression, indicating that the learned token selection strategy remains effective across different token budgets after adaptation to a different omni-modal backbone. These results further support the robustness of OmniZPD in cross-backbone settings. Bold and underlined values denote the best and second-best compressed results, respectively.

\begin{table}[t]
\centering
\caption{Comparison on MiniCPM-o 4.5 under different audio-visual token retention ratios.}
\label{tab:app_minicpm_budgets}
\begingroup
\small
\setlength{\tabcolsep}{5.0pt}
\renewcommand{\arraystretch}{1.05}
\begin{adjustbox}{max width=\columnwidth}
\begin{tabular}{lcccc}
\toprule
\textbf{Method} & \textbf{Retained} & \textbf{DailyOmni} &
\textbf{WorldSense} & \textbf{AVUTBench} \\

\midrule
Random & 10\% & 55.35 & 40.21 & 52.14 \\
OmniZip       & 10\% & \uline{61.04} & 43.52 & 56.70 \\
DASH          & 10\% & 59.61 & 42.89 & \uline{57.49} \\
OmniRefine    & 10\% & 60.46 & \uline{43.70} & 57.02 \\
OmniZPD       & 10\% & \textbf{64.08} & \textbf{44.98} & \textbf{58.62} \\

\midrule
Random & 20\% & 62.38 & 43.78 & 59.05 \\
OmniZip       & 20\% & \uline{66.72} & 47.62 & 61.64 \\
DASH          & 20\% & 65.96 & \uline{48.15} & \uline{61.81} \\
OmniRefine    & 20\% & 63.64 & 47.79 & 60.21 \\
OmniZPD       & 20\% & \textbf{67.97} & \textbf{49.01} & \textbf{63.27} \\
\bottomrule
\end{tabular}
\end{adjustbox}
\endgroup
\end{table}

\section{Unified Audio-Visual Selector Algorithm}
\label{app:selector_algorithm}

We provide the complete procedure of the unified audio-visual selector in Algorithm~\ref{alg:selector}. The selector jointly incorporates token content, query semantics, modality identity, temporal context, and the target retention ratio to estimate token importance. Audio and video tokens are then selected independently under modality-specific budgets, using stochastic Gumbel Top-$K$ sampling during training and deterministic Top-$K$ selection at inference.

\begin{algorithm}[H]
\caption{Unified Audio-Visual Token Selection}
\label{alg:selector}
\small
\begin{algorithmic}

\Require $X^a,X^v$: audio/video tokens; $\bar q$: textual context;
$t$: normalized temporal positions; $r$: retention ratio
\Ensure Selected tokens $\mathcal S$; normalized scores $\tilde{s}$

\State $X \gets \operatorname{Concat}(X^a,X^v)$
\State Record modality $m_j$, normalized time $t_j$, and original index of each $x_j\in X$

\Statex
\Statex \textbf{Stage I: Context-Aware Token Scoring}

\For{each token $x_j\in X$}
    \State $z_j\gets\operatorname{TokenProj}(x_j)$,
    \quad
    $e_j^m\gets\operatorname{ModalityEmbed}(m_j)$,
    \quad
    $e_j^t\gets\operatorname{TimeProj}(t_j)$
\EndFor

\State $q'\gets\operatorname{QueryProj}(\bar q)$,
\qquad
$e^r\gets\operatorname{BudgetEmbed}(r)$

\State Partition tokens into shared temporal bins
$\{\mathcal I_b\}_{b=1}^{B}$ according to $t_j$

\For{each non-empty temporal bin $b$}
    \State
    $c_b\gets
    \operatorname{ContextProj}\!\left(
    |\mathcal I_b|^{-1}
    \sum_{j\in\mathcal I_b}z_j
    \right)$
\EndFor

\For{each token $x_j\in X$}
    \State
    $h_j\gets
    z_j+q'+c_{b(j)}+e_j^m+e_j^t+e^r$
    \State
    $s_j\gets
    \sigma\!\left(\operatorname{ScoreHead}(h_j)\right)$
\EndFor

\State
$\tilde{s}^{\,m}
\gets
\operatorname{Norm}_{m}(s^m),
\quad m\in\{a,v\}$

\Statex
\Statex \textbf{Stage II: Modality-Wise Token Selection}

\For{$m\in\{a,v\}$}
    \State
    $K_m\gets
    \max\!\left\{1,\operatorname{round}(rN_m)\right\}$

    \If{training}
        \State
        $g_j^m\overset{\mathrm{i.i.d.}}{\sim}\operatorname{Gumbel}(0,1)$;
        \quad
        $\hat{s}_j^m\gets\tilde{s}_j^m/T+g_j^m$
        \State
        $\omega_m\gets\operatorname{TopK}(\hat{s}^m,K_m)$
        \State
        Compute $\log\pi_m(\omega_m)$ via the Plackett--Luce likelihood
    \Else
        \State
        $\omega_m\gets\operatorname{TopK}(\tilde{s}^m,K_m)$
    \EndIf
\EndFor

\State
$\mathcal I\gets\operatorname{Concat}(\omega_a,\omega_v)$
\State
$\mathcal S\gets\operatorname{RestoreOriginalOrder}(\mathcal I)$

\State \Return $\mathcal S,\tilde{s}$

\end{algorithmic}
\end{algorithm}

\section{Additional Qualitative Visualizations}
\label{app:additional_qualitative}

\begin{figure}[t]
    \centering
    \includegraphics[width=\linewidth]{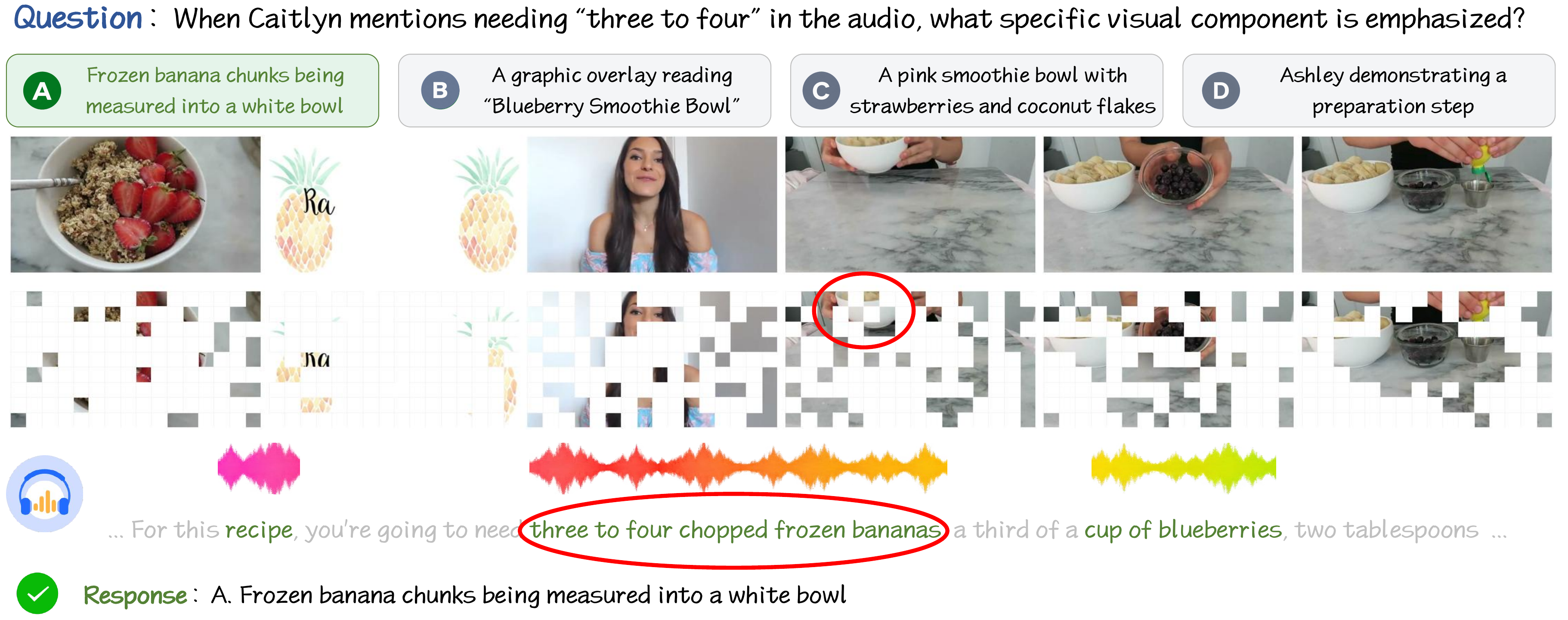}
    \caption{
    Cross-modal evidence preservation guided by audio cues.
    When the question asks which visual content corresponds to the phrase
    ``three to four'' in the audio, OmniZPD preserves the key speech segment
    ``three to four chopped frozen bananas'' together with the temporally aligned
    visual regions containing the frozen bananas and the white bowl.
    Although substantial irrelevant audio-visual tokens are removed, the retained
    cross-modal evidence remains sufficient to support the correct answer A.
    }
    \label{fig:qualitative_appendix_case1}
\end{figure}

\begin{figure}[t]
    \centering
    \includegraphics[width=\linewidth]{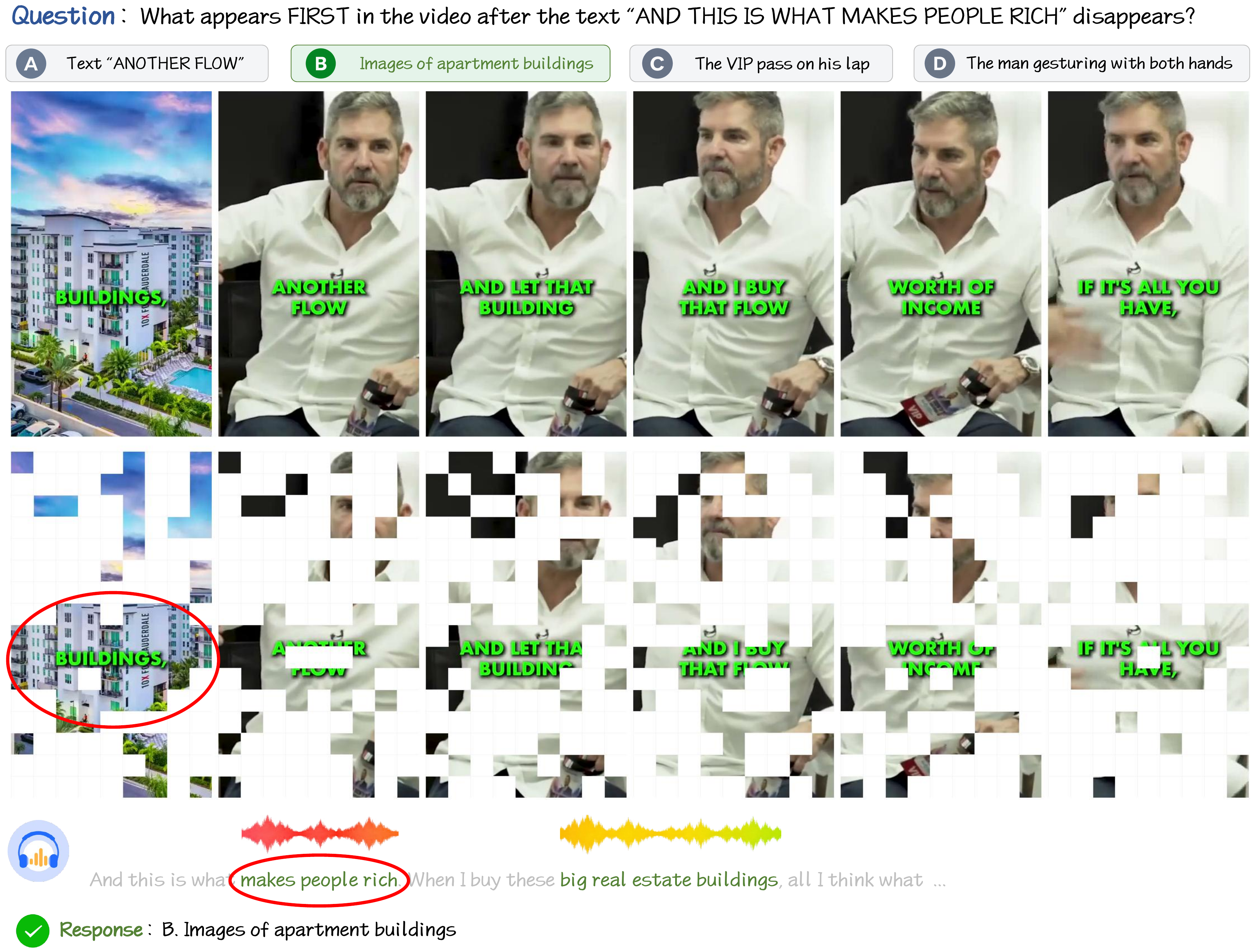}
    \caption{
    Preservation of key visual evidence for temporal reasoning.
    For the temporal-order question asking what appears first after the specified
    text disappears, OmniZPD concentrates the limited token budget on the relevant
    time point, preserving the main visual regions containing the apartment
    buildings while removing substantial redundant content from neighboring frames.
    The retained information is sufficient to support the correct answer B.
    }
    \label{fig:qualitative_appendix_case2}
\end{figure}

\begin{figure}[t]
    \centering
    \includegraphics[width=\linewidth]{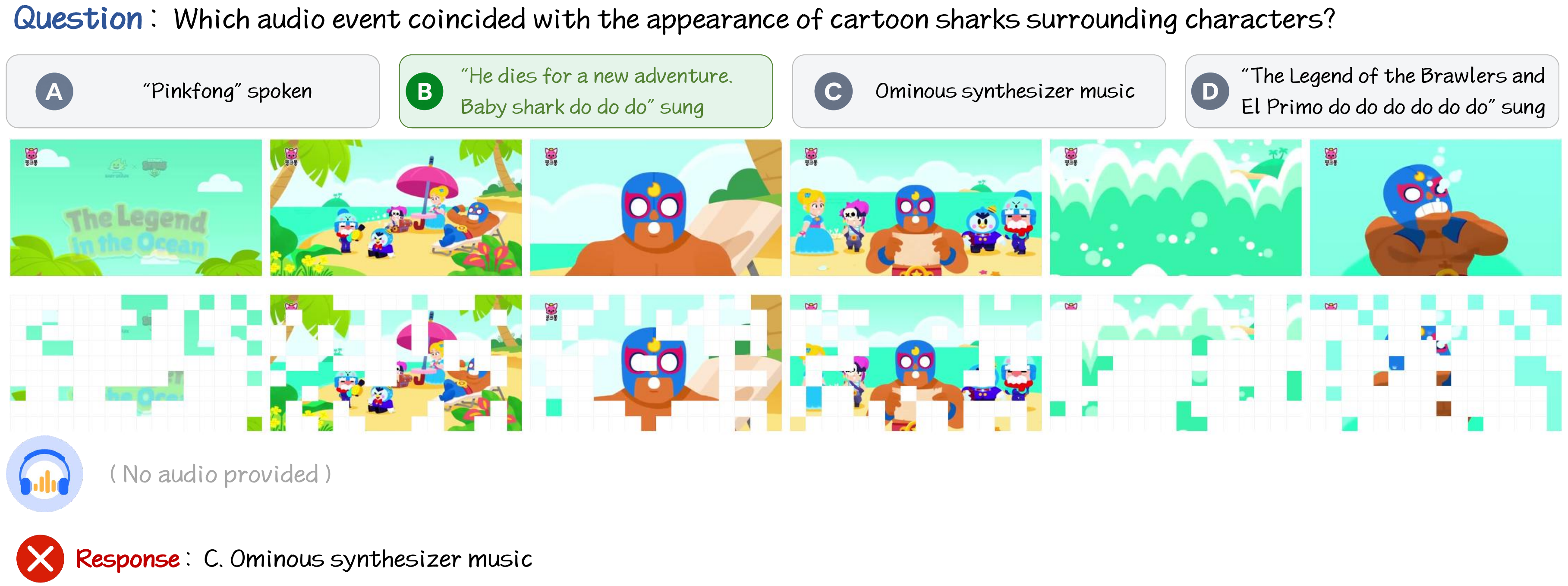}
    \caption{
    Failure case under incomplete multimodal evidence.
    The question requires identifying the audio event associated with the appearance
    of cartoon sharks, while the original sample provides no usable audio evidence.
    As a result, even the full-token input is insufficient for reliable prediction.
    Despite the incorrect answer, OmniZPD still preserves visually informative
    regions containing the main characters and scene context, indicating that the
    failure is primarily caused by missing source information rather than the loss
    of critical visual evidence during compression.
    }
    \label{fig:qualitative_appendix_case3}
\end{figure}

Figure~\ref{fig:qualitative_appendix_case1} illustrates how OmniZPD preserves
query-relevant cross-modal evidence. In this example, the question requires the
model to associate the phrase ``three to four'' in the audio with the
corresponding visual content. OmniZPD retains the key speech segment
``three to four chopped frozen bananas'' together with the temporally aligned
visual regions containing the frozen bananas and the white bowl. Although a
large number of unrelated audio and visual tokens are removed, the retained
evidence still provides a clear cross-modal correspondence and is sufficient
to support the correct answer. This case shows that OmniZPD can preserve
complementary information across modalities according to the query, rather
than relying only on saliency within a single modality.

Figure~\ref{fig:qualitative_appendix_case2} demonstrates the ability of OmniZPD
to preserve temporally relevant visual evidence. Unlike a static recognition
task, this question requires identifying the first visual event that appears
after a specified textual cue disappears. OmniZPD concentrates the available
token budget around the relevant temporal position and preserves the major
visual regions containing the apartment buildings, while removing substantial
redundant content from neighboring frames. The retained visual evidence is
sufficient to support the correct answer. This example suggests that OmniZPD
can prioritize information with temporal discriminative value when the query
depends on event ordering.

Figure~\ref{fig:qualitative_appendix_case3} presents a complementary failure
case caused by incomplete input evidence. The question asks which audio event
coincides with the appearance of cartoon sharks and therefore requires audio
information for reliable prediction. However, no usable audio evidence is
provided in the original sample, meaning that even the full-token input lacks
the information required to answer the question reliably. Although the final
prediction is incorrect, OmniZPD still preserves informative visual regions
containing the main characters, their interactions, and the surrounding scene.
This indicates that the failure mainly arises from missing source-modality
information rather than from discarding critical visual evidence during token
compression.

Overall, these three cases illustrate OmniZPD from complementary perspectives,
including cross-modal evidence alignment, temporal event localization, and
failure under incomplete multimodal input. The first two cases show that
OmniZPD can retain compact but task-relevant evidence under a limited token
budget, while the third highlights a practical limitation when the original
input itself lacks the modality required by the question. Together, these
examples provide a more complete view of the token-selection behavior of
OmniZPD in both successful and failure cases.

\end{document}
\fi

\end{document}